\documentclass[10pt,twocolumn,letterpaper]{article}
\usepackage[T1]{fontenc}
\usepackage[pagenumbers]{cvpr}
\usepackage{graphicx}
\usepackage{amsmath}
\usepackage{amssymb}
\usepackage{booktabs}
\usepackage{placeins}

\newcommand{\method}{PlanePruner}

\newcommand{\unitmethod}{PlanePruner ($\alpha=1$)}
\newcommand{\PPScanQA}{30.10}
\newcommand{\PPSQAThreeD}{48.96}
\newcommand{\PPVSI}{47.02}
\newcommand{\PPUnitScanQA}{29.90}
\newcommand{\PPUnitSQAThreeD}{48.68}
\newcommand{\PPUnitVSI}{46.76}
\newcommand{\PPAppearanceScanQA}{29.93}
\newcommand{\PPAppearanceSQAThreeD}{47.06}
\newcommand{\PPAppearanceVSI}{40.88}
\newcommand{\PPGenericScanQA}{29.35}
\newcommand{\PPGenericSQAThreeD}{47.09}
\newcommand{\PPGenericVSI}{40.16}
\newcommand{\PPShuffledScanQA}{30.16}
\newcommand{\PPShuffledSQAThreeD}{47.85}
\newcommand{\PPShuffledVSI}{42.94}
\newcommand{\PPImageGenericScanQA}{29.48}
\newcommand{\PPImageGenericSQAThreeD}{47.29}
\newcommand{\PPImageGenericVSI}{41.68}
\newcommand{\PPImagePlaneScanQA}{29.67}
\newcommand{\PPImagePlaneSQAThreeD}{48.17}
\newcommand{\PPImagePlaneVSI}{44.70}
\newcommand{\PPNoResidualScanQA}{30.52}
\newcommand{\PPNoResidualSQAThreeD}{48.56}
\newcommand{\PPNoResidualVSI}{40.59}
\newcommand{\PPLowScanQA}{28.86}
\newcommand{\PPLowSQAThreeD}{47.71}
\newcommand{\PPLowVSI}{45.77}
\newcommand{\PPHighScanQA}{30.97}
\newcommand{\PPHighSQAThreeD}{49.64}
\newcommand{\PPHighVSI}{46.34}

\newcommand{\PPGainGenericVSI}{6.86}

\newcommand{\PPImageEncodingGainScanQA}{0.19}
\newcommand{\PPInteractionScanQA}{0.56}
\newcommand{\PPImageEncodingGainSQAThreeD}{0.88}
\newcommand{\PPInteractionSQAThreeD}{0.99}
\newcommand{\PPImageEncodingGainVSI}{3.02}
\newcommand{\PPInteractionVSI}{3.84}

\newcommand{\PPCoVeRAdaptScanQA}{29.54}
\newcommand{\PPCoVeRAdaptSQAThreeD}{48.59}
\newcommand{\PPCoVeRAdaptVSI}{45.47}
\newcommand{\PPZipAdaptScanQA}{29.90}
\newcommand{\PPZipAdaptSQAThreeD}{48.88}
\newcommand{\PPZipAdaptVSI}{40.12}
\newcommand{\PPPostScanQA}{29.84}
\newcommand{\PPPostSQAThreeD}{48.68}
\newcommand{\PPPostVSI}{45.97}

\newcommand{\PPVSIObjCount}{60.37}
\newcommand{\PPVSIAbsDist}{40.02}
\newcommand{\PPVSIObjSize}{64.09}
\newcommand{\PPVSIRoomSize}{41.74}
\newcommand{\PPVSIRelDist}{50.56}
\newcommand{\PPVSIRelDir}{46.89}
\newcommand{\PPVSIRoutePlan}{27.32}
\newcommand{\PPVSIApprOrder}{45.15}

\definecolor{linkblue}{rgb}{0.14,0.34,0.58}
\usepackage[breaklinks,colorlinks,allcolors=linkblue,bookmarksnumbered]{hyperref}
\hypersetup{pdftitle={PlanePruner: Plane-Guided Visual Token Compression for 3D Spatial Reasoning}}
\title{PlanePruner: Plane-Guided Visual Token Compression for 3D Spatial Reasoning}

\hypersetup{pdfauthor={Yu Zhou, Yuze He, Mengfei Xia, Sheng Ye, Changsong Lei, Kairui Wen, Shaocong Wang, Yong-Jin Liu}}
\newcommand{\ppbyline}{\parbox{0.97\textwidth}{\centering
\mbox{Yu Zhou\textsuperscript{1,2}}\quad \mbox{Yuze He\textsuperscript{1}}\quad \mbox{Mengfei Xia\textsuperscript{2}}\quad \mbox{Sheng Ye\textsuperscript{1}}\\[3pt]
\mbox{Changsong Lei\textsuperscript{1,2}}\quad \mbox{Kairui Wen\textsuperscript{1}}\quad \mbox{Shaocong Wang\textsuperscript{1}}\quad \mbox{Yong-Jin Liu\textsuperscript{1,}\thanks{Corresponding author.}}\par
\vspace{4pt}{\normalsize \textsuperscript{1}Tsinghua University\quad\allowbreak \textsuperscript{2}Ant Group\par}
}}
\author{\ppbyline}
\makeatletter
\patchcmd{\@maketitle}{\vskip .375in}{\vskip .04in}{}{}
\patchcmd{\@maketitle}{\vspace*{24pt}}{\vspace*{11pt}}{}{}
\patchcmd{\@maketitle}{\vspace*{12pt}}{\vspace*{3pt}}{}{}
\makeatother

\makeatletter
\newenvironment{datablock}{\par\medskip\noindent\begin{minipage}{\linewidth}\def\@captype{table}\captionsetup{hypcap=false}\centering}{\end{minipage}\par\medskip}

\makeatother
\begin{document}
\maketitle
\begin{abstract}
Enabling vision-language models (VLMs) to understand three-dimensional scenes is an important step toward reasoning about the physical world. Multi-view observations provide complementary evidence for spatial understanding, but encoding them produces long visual token sequences that are costly to process. Visual token compression can reduce this cost, but must preserve the spatial information needed for downstream reasoning. Planar surfaces offer a compact structural prior for indoor scenes: observations covering the same fitted surface can be aggregated together, while surface orientation and location provide geometric cues to preserve in compressed features. Building on this prior, we propose PlanePruner, a plane-guided visual token compression framework for 3D spatial reasoning that combines aggregation guided by shared surfaces with feature enhancement before pooling. A lightweight encoder adds a learned feature update, or residual, derived from appearance, patch geometry, and plane descriptors. Answer supervision jointly trains this encoder and language-model adapters, yielding question-independent scene representations that can be reused across queries. Under a common backbone and visual-token cap, PlanePruner outperforms the visual token compression methods evaluated in our main comparison on VSI-Bench, ScanQA, and SQA3D, with the strongest gains on VSI-Bench. It achieves an overall VSI-Bench score of \PPVSI{} while compressing 2,420 visual tokens to 512.
\end{abstract}

\section{Introduction}
\label{sec:intro}
A vision-language model (VLM) reasoning about a physical environment should be able to estimate object dimensions, count objects, and identify spatial relationships~\cite{azuma2022scanqa,ma2023sqa3d,zheng2024video3d}. The visual evidence needed for these tasks can be distributed across multiple viewpoints. Additional video frames reveal occluded objects and surfaces, providing complementary information about the scene. Encoding more frames, however, lengthens the visual sequence processed by the language model and increases inference cost. Visual token compression can reduce this cost and allow information from more frames to fit within a limited visual-token budget. This calls for compact scene representations that preserve the spatial evidence needed for downstream 3D reasoning.

\begin{figure}[t]
\centering
\includegraphics[width=\linewidth]{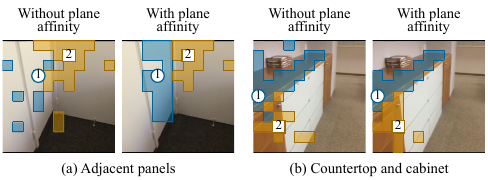}
\caption{\textbf{Same representatives, different aggregation.} Plane compatibility reduces cross-surface mixing at a fixed token budget in ScanNet examples. Colors show dominant assignments to two marked output tokens; pooling remains soft.}
\label{fig:plane_motivation}
\end{figure}

Existing visual token compression methods reduce redundancy through visual importance, spatial coverage, and feature merging~\cite{baek2026threedzip,bui2026cover,qu2026hisc,yang2024visionzip,zhang2024vispruner}. For spatial reasoning, however, appearance similarity and proximity do not always indicate that observations belong to a common surface. For example, neighboring patches on a white wall and a white tabletop may look similar despite their different surface orientations. Aggregation based only on appearance and distance can assign these patches substantial weight in the same output token, potentially obscuring this geometric distinction. Figure~\ref{fig:plane_motivation} illustrates how plane compatibility changes aggregation content in real scenes while keeping representative positions and the token budget fixed. Using 3D positions and local normals as patchwise attributes provides geometric cues, but does not explicitly identify which patches cover the same fitted plane. This information can guide which patches are combined, while the orientation and position of their planes can be encoded into the patch features before aggregation.

Planar surfaces provide a simple yet useful structural prior for this problem. We fit planes to identify which patches cover the same planar surface and to distinguish surfaces with the same orientation but different positions. A patch may straddle several surfaces; we record the fraction of its image area covered by each fitted plane. During within-view aggregation, these fractions favor combining patches that cover the same fitted plane. Plane orientation, location, coverage, and fitting quality also provide geometric descriptors for enhancing visual features. Planes thus serve two complementary roles: guiding which observations contribute to a compressed token and providing structural information to encode before feature aggregation.

\begin{figure*}[t]
\centering
\includegraphics[width=\linewidth]{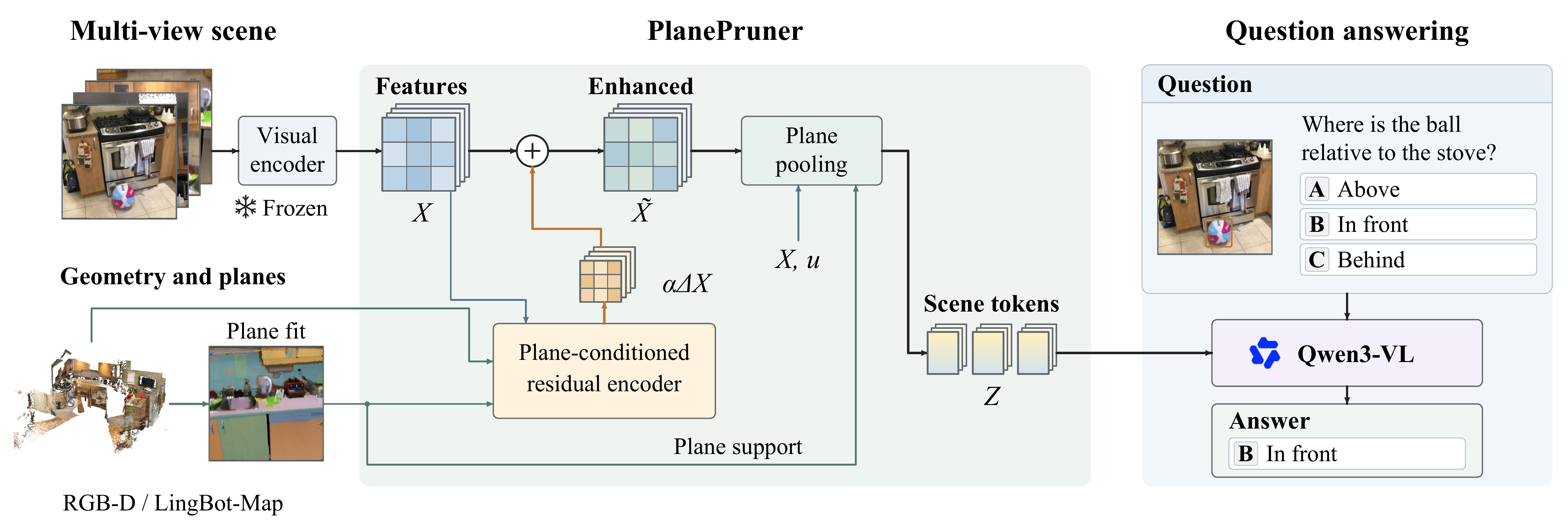}
\caption{\textbf{Overview of PlanePruner.} A frozen visual encoder extracts multi-view features; measured RGB-D or frozen LingBot-Map supplies geometry for plane fitting. Plane information guides feature enhancement and aggregation into reusable scene tokens. Here $X$, $\widetilde X$, and $Z$ denote source, enhanced, and compressed features; $u$ denotes image coordinates, $\Delta X$ learned updates, and $\alpha$ their strength. The residual encoder and language adapters are trained with answer supervision. Scene imagery is real; token glyphs and the question--answer example are illustrative.}
\label{fig:overview}
\end{figure*}

We propose PlanePruner, a plane-guided compression framework shown in Figure~\ref{fig:overview}. This local aggregation preserves the per-view representation layout, while the resulting compressed tokens from multiple views are jointly processed by the downstream VLM for spatial reasoning. A lightweight encoder combines appearance and patch geometry with plane orientation, location, and fitting quality to produce a learned feature update, or residual. Adding this update before pooling allows local surface information to shape each source feature before observations are averaged. We jointly optimize the encoder and language adapters through answer supervision to make the enhanced features useful for scene question answering. Compression is independent of the current question, so the scene tokens can be reused across queries.

We evaluate spatial reasoning transfer on VSI-Bench~\cite{yang2025vsibench}, in-domain question answering on ScanQA~\cite{azuma2022scanqa}, and situated question-answering transfer on SQA3D~\cite{ma2023sqa3d}. Under a common backbone, input views, and visual-token cap, PlanePruner outperforms the compression methods evaluated in our main comparison across all three benchmarks, with the strongest gains on VSI-Bench. Its overall VSI-Bench advantage persists when CoVeR~\cite{bui2026cover} and 3DZip~\cite{baek2026threedzip} receive matched answer-supervised adaptation. Capacity-matched and correspondence controls further support the contribution of aligned plane information, while aggregation and encoding-placement studies support the complementary roles of surface-compatible pooling and local feature enhancement.

Our main contributions are as follows:

\begin{itemize}
\item We introduce PlanePruner, a plane-guided visual token compression framework that uses planar structure to construct compact representations for multi-view spatial reasoning. Under a common backbone and visual-token cap, it outperforms the compression methods evaluated in our main comparison on VSI-Bench, ScanQA, and SQA3D, with the strongest gains on VSI-Bench.
\item We design plane-compatible local aggregation that combines patch-to-plane area fractions with appearance similarity and spatial proximity, using shared surface structure to guide source contributions to compressed tokens.
\item We develop a lightweight pre-aggregation residual encoder that incorporates surface orientation, location, and fitting quality into source features. Joint answer-supervised adaptation of the encoder and language adapters makes this structural enhancement useful for scene question answering.
\end{itemize}

\section{Related work}
\paragraph{Vision-language models and spatial understanding.}
Vision-language models extend large language models with visual inputs for image and video understanding. General-purpose models such as Qwen3-VL~\cite{bai2025qwen3vl} provide a foundation for reasoning over multiple images and video frames. To support 3D scene understanding, Video-3D LLM~\cite{zheng2024video3d} and LLaVA-3D~\cite{zhu2025llava3d} associate visual features with 3D positions, while 3D-LLaVA~\cite{deng2025threedllava} adopts point-cloud representations. Depth cues, spatial language supervision and reconstruction objectives further enrich geometric representations~\cite{cheng2024spatialrgpt,wang2025spatialclip,hu2026g2vlm}. PlanePruner addresses the complementary problem of preserving spatial information when compressing multi-view observations under a limited token budget.

\paragraph{Image and video token compression.}
VisionZip~\cite{yang2024visionzip}, VisPruner~\cite{zhang2024vispruner} and DivPrune~\cite{alvar2025divprune} exploit visual saliency or diversity; ToMe~\cite{bolya2023tome} and ApET~\cite{ma2026apet} use feature similarity or approximation criteria. V-CAST~\cite{lin2026vcast} allocates tokens through temporal curvature and spatial selection while preserving retained coordinates. Encoder pruning~\cite{wang2026earlytom}, temporal reuse~\cite{wang2026stc} and decoder pruning~\cite{chen2024fastv} target different computation; PruneVid~\cite{huang2025prunevid} and the GroupRoute stage of GeoGR~\cite{zheng2026geogr} use question-conditioned relevance during language-model inference. PlanePruner compresses after visual encoding and before language decoding, producing question-independent scene features. PlanePruner supplements appearance and proximity with fitted-plane coverage to guide aggregation, and encodes plane geometry into visual features.

\paragraph{Geometry-guided structured compression.}
CoVeR~\cite{bui2026cover} selects tokens using only their 3D coordinates to improve spatial coverage under an exact scene budget. SeGPruner~\cite{li2026segpruner} combines semantic saliency with geometric diversity. Geo3DPruner~\cite{li2026geo3dpruner} uses geometry-encoder attention to select representative tokens within voxels and a spatially diverse subset of voxels. 3DZip~\cite{baek2026threedzip} combines coarse voxelization, feature-diversity-based anchor selection and spatially constrained merging. HiSC~\cite{qu2026hisc} combines geometric--semantic graph merging before the language model with hierarchical cluster-based pruning inside it. Merge3D~\cite{pan2026merge3d} and CORE~\cite{lei2026core} further explore joint 2D--3D and object-centric merging. These methods exploit spatial coverage, connectivity, or object structure without explicitly modeling which patches cover the same fitted plane. PlanePruner records the fraction of each patch covered by each fitted plane and uses these fractions to guide aggregation. It also encodes plane orientation, position, and fitting quality before aggregation, using the same plane information to guide both feature combination and enhancement.

\paragraph{Learning compact visual representations.}
DynamicViT~\cite{rao2021dynamicvit} and TokenLearner~\cite{ryoo2021tokenlearner} learn token selection or pooling. TokenPacker~\cite{li2024tokenpacker} injects multilevel regional features into coarse visual queries, and LLaVA-Mini~\cite{zhang2025llavamini} pre-fuses visual evidence into text. Complementarily, PPE~\cite{huang2026ppe} preserves positional information during merging without additional parameters. PlanePruner learns a residual feature update from appearance, patch geometry, and plane descriptors, encoding surface orientation, location, and fitting quality before pooling. Joint answer supervision of the encoder and language adapters makes these updates useful for scene question answering. Together, plane-compatible aggregation and pre-pooling enhancement organize source contributions and enrich their content without adding tokens or changing representative positions.

\section{PlanePruner}
\label{sec:method}
PlanePruner compresses multi-view visual observations into compact scene tokens for 3D spatial reasoning. Our central idea is to use planar structure in two complementary ways: shared surface coverage guides how observations are aggregated, while surface geometry enriches their features before aggregation. Figure~\ref{fig:overview} illustrates this coupling.

Given $F$ input views, a frozen visual encoder produces $N$ source features of dimension $D$, stacked as rows in $X\in\mathbb R^{N\times D}$. For an output budget $B<N$, we construct $B$ scene features in $Z\in\mathbb R^{B\times D}$. Let $W\in\mathbb R^{B\times N}$ be the aggregation matrix, $\Delta X\in\mathbb R^{N\times D}$ the learned source-feature updates, and $\alpha$ a scalar controlling their strength. The framework is
\begin{equation}
Z=W(X+\alpha\Delta X).
\label{eq:readout}
\end{equation}
The two terms inside the parentheses combine visual evidence with learned structural information. Plane coverage determines source contributions through $W$, and plane-conditioned encoding produces $\Delta X$. We first describe their shared plane representation (Sec.~\ref{sec:geometry}), then the two modules (Secs.~\ref{sec:surface} and~\ref{sec:residual}) and their joint training (Sec.~\ref{sec:training}).
\subsection{Plane representation}
\label{sec:geometry}
A planar surface provides both a cue for relating observations and a description of their orientation and location. We extract this information at the patch resolution used by the visual encoder. Depth and calibrated cameras provide a common geometric input for measured RGB-D~\cite{dai2017scannet} and image-based reconstruction~\cite{wang2024dust3r,wang2025vggt}. Our RGB-only setting uses frozen LingBot-Map~\cite{chen2026lingbotmap} to estimate depth, intrinsics, and poses from the answering views. We back-project valid pixels, fit planes within each view, and refine boundaries with RGB edges and SAM~2~\cite{ravi2024sam2} masks.

To relate patches to surfaces, let $f\in\{1,\ldots,F\}$ index a frame, $K_f$ its number of fitted planes, and $k\in\{1,\ldots,K_f\}$ a local plane index. For source patch $i\in\{1,\ldots,N\}$ in frame $f$, define $p_{ik}$ as the fraction of its image area covered by plane $k$, and collect the fractions in $p_i=(p_{i1},\ldots,p_{iK_f})^\top$. A boundary patch can cover several planes, while uncovered pixels contribute zero; the fractions therefore need not sum to one. Comparing these vectors reveals shared surface coverage for aggregation. The associated plane parameters provide orientation and location for feature encoding. Dataset-specific inputs are given in Sec.~\ref{sec:protocol}; extraction details and LingBot-Depth~\cite{tan2026lingbotdepth} completion controls are in the supplement.

\subsection{Plane-compatible token aggregation}
\label{sec:surface}
Nearby patches with similar appearance can lie on different surfaces. We therefore use shared plane coverage alongside appearance and proximity to determine their contributions to a compressed token. This enables surface structure to guide feature mixing even when appearance alone is ambiguous.

\paragraph{Representative observations.}
We distribute the output budget approximately uniformly across views and divide each view's outputs between individually retained patches and aggregation anchors. Appearance-based farthest-point sampling selects diverse retained patches; image-space farthest-point sampling selects anchors from the remaining patches. The retained outputs preserve individual observations, while anchors summarize the remaining evidence. These deterministic representatives are selected independently of planes; their allocation and initialization are specified in Sec.~\ref{sec:protocol} and the supplement.

Let $j\in\{1,\ldots,B\}$ index an output and $\rho(j)$ its representative source patch. Within a frame $f$, let $\mathcal U_f$ contain all source indices not directly retained, including anchor sources, and let $\mathcal A_f$ contain the anchor-output indices. For source $i$, let $x_i$ be its feature vector from row $i$ of $X$ and $u_i\in\mathbb R^2$ its normalized image-grid coordinates.

\paragraph{Aggregation guided by shared surfaces.}
Let $\lambda_a$, $\lambda_u$, and $\lambda_p$ weight appearance similarity, image distance, and shared plane coverage, respectively, and let $\cos(\cdot,\cdot)$ denote cosine similarity. For source $i\in\mathcal U_f$ and anchor output $j\in\mathcal A_f$, their compatibility score $\ell_{ij}$ is
\begin{equation}
\begin{aligned}
\ell_{ij}={}&\lambda_a\cos(x_i,x_{\rho(j)})
-\lambda_u\|u_i-u_{\rho(j)}\|^2\\
&+\lambda_p p_i^\top p_{\rho(j)}.
\end{aligned}
\label{eq:pool}
\end{equation}
The first two terms favor visually related, nearby observations. The last adds affinity when the patches cover the same fitted planes, making their surface relationship part of the aggregation decision. Area fractions allow this cue to remain meaningful for patches spanning a surface boundary.

Let $A_{ij}$ be the source-to-anchor assignment weight and $W_{ji}$ the final contribution of source $i$ to output $j$. We first normalize each source's assignments across anchors, then normalize each anchor's accumulated weights:
\begin{equation}
A_{ij}=\frac{\exp\ell_{ij}}{\sum_{j'\in\mathcal A_f}\exp\ell_{ij'}},
\qquad
W_{ji}=\frac{A_{ij}}{\sum_{i'\in\mathcal U_f}A_{i'j}}.
\label{eq:weights}
\end{equation}
A directly retained output has $W_{j,\rho(j)}=1$ and zero elsewhere. A plane may contribute to several outputs, and all three cues jointly determine the weights. We construct $W$ from the original frozen features: surface information changes source contributions while preserving the selected positions and output count. Figure~\ref{fig:plane_motivation} displays the dominant assignments $\arg\max_j A_{ij}$; its control disables only the plane-affinity term ($\lambda_p=0$).

\subsection{Pre-aggregation plane-conditioned encoding}
\label{sec:residual}
Surface-compatible aggregation controls how observations are mixed, but does not explicitly encode fitted surface parameters into their features. Our second module learns a feature update from local appearance and geometry before pooling. This makes surface orientation, location, and fitting quality available when constructing the compressed representation.

\paragraph{Encoding local surface geometry.}
We express geometry in the first camera frame, normalized by the scene's median positive depth. For a fitted plane, let $n\in\mathbb R^3$ be its unit normal, $d\in\mathbb R$ its offset, and $\xi\in\mathbb R^3$ a point satisfying $n^\top\xi+d=0$. The equivalent parameters $(-n,-d)$ describe the same surface. To avoid making its encoding depend on this arbitrary sign, define $\operatorname{symvec}$ to extract a symmetric matrix's diagonal entries followed by entries $(1,2),(1,3),(2,3)$. With brackets denoting concatenation, our plane descriptor $\psi(n,d)$ is
\begin{equation}
\psi(n,d)=\big[\operatorname{symvec}(nn^\top),\,-dn\big].
\label{eq:invariant}
\end{equation}
Its first six components describe orientation and its last three give the plane's closest point to the origin. Both are unchanged by the joint sign reversal. The descriptor thus encodes orientation and location consistently within the scene coordinate frame.

Let $(n_k,d_k)$ describe plane $k$ in frame $f$, and let $c_i=\sum_{k=1}^{K_f}p_{ik}$ be patch $i$'s fitted-plane coverage. Define $\bar\psi_i$ as its coverage-weighted plane descriptor and $r_i$ as its coverage and fitting-quality statistics. Their concatenation $s_i$ is, for $c_i>0$,
\begin{equation}
\bar\psi_i=\frac{1}{c_i}\sum_{k=1}^{K_f}p_{ik}\psi(n_k,d_k),
\qquad s_i=[\bar\psi_i,r_i].
\label{eq:patchplane}
\end{equation}
The statistics distinguish well-supported surfaces from mixed or weakly fitted patches. If no fitted plane covers a patch, we set $\bar\psi_i=0$ and retain its coverage and validity statistics. The supplement specifies all descriptor channels.

\paragraph{Learning structural feature updates.}
For each source patch, let $a_i$ summarize its layer-normalized appearance by channel-group averaging, and let $g_i$ describe its 3D center, extent, and depth statistics. Together with the plane descriptor, they form $h_i=[a_i,g_i,s_i]$. Let $f_\theta$ be a two-layer multilayer perceptron (MLP) with trainable parameters $\theta$ and a Gaussian error linear unit (GELU) activation. Its update $\Delta x_i$ and the enhanced feature $\widetilde x_i$ are
\begin{equation}
\Delta x_i=f_\theta(h_i),
\qquad \widetilde x_i=x_i+\alpha\Delta x_i.
\label{eq:residual}
\end{equation}
Stacking the updates gives $\Delta X$ in Eq.~\eqref{eq:readout}. The output projection starts at zero, so training begins with the original visual features and learns structural corrections through answer supervision. Aggregating the enhanced features with $W$ lets the same surface information guide both source contributions and their encoded content.

\paragraph{Encoding before feature mixing.}
Local appearance and surface geometry interact before their features are averaged. Encoding only the average can lose distinctions between groups with similar means but different local feature combinations. Let $H$ stack the source descriptors $h_i$ as rows, and apply $f_\theta$ row by row to a matrix. Nonlinear encoding and aggregation do not commute in general, i.e.,
\begin{equation}
Wf_\theta(H)\ne f_\theta(WH).
\label{eq:noncommute}
\end{equation}
The left side allows each patch's geometry to condition its update before mixing; the right side encodes descriptors that have already been averaged. This motivates our pre-aggregation design. Table~\ref{tab:placement} evaluates its benefit with a matched post-aggregation control.

\subsection{Joint training and scene reuse}
\label{sec:training}
We jointly train the residual encoder and language adapters so that the encoded surface information supports question answering. Let $\phi$ denote the trainable low-rank adaptation (LoRA)~\cite{hu2021lora} parameters in the language model's query and value projections. For a question $q$ and target answer $y=(y_1,\ldots,y_T)$ of length $T$, let $y_{<t}$ be the ground-truth prefix before token $t$. Denote the scene features produced with encoder parameters $\theta$ by $Z_\theta$, and the adapted language model's conditional token distribution by $P_\phi$. We minimize the answer cross-entropy loss $\mathcal L_{\rm QA}$:
\begin{equation}
\mathcal L_{\rm QA}(\theta,\phi)=-\frac1T\sum_{t=1}^{T}
\log P_\phi(y_t\mid y_{<t},q,Z_\theta).
\label{eq:training}
\end{equation}
The visual backbone, geometry frontend, descriptors, aggregation weights, and representative positions remain fixed. Answer supervision reaches the residual through $W$, adapting the feature content to downstream reasoning while maintaining the compression layout.

Compression takes only the scene views as input. It enhances the main visual stream and applies the same $W$ to Qwen3-VL's three auxiliary DeepStack streams. Outputs retain their representatives' original rotary-position coordinates and sequence order; text and separators lie outside the visual budget. The resulting scene features can therefore be prepared once and reused across questions, with a separate language-decoding pass for each answer. Network dimensions, hyperparameters, and training settings are given in Sec.~\ref{sec:protocol} and the supplement.

\section{Experiments}
\label{sec:experiments}
\begin{table*}[!t]
\caption{\textbf{Compression comparison on Qwen3-VL with 20 views.} Full is a 2,420-token uncompressed reference; compressed methods use a 512-token cap. Bold marks the best compressed results. VSI-Bench Avg. is the primary metric, equally weighting eight tasks; ScanQA/SQA3D report EM. Baselines share the Full-trained checkpoint; PlanePruner jointly trains its residual encoder and language adapters.}
\label{tab:comparison}\label{tab:vsi}\label{tab:qwenfrozen}
\centering\small\setlength{\tabcolsep}{2pt}
\begin{tabular*}{\textwidth}{@{\extracolsep{\fill}}lrrrrrrrrrrr@{}}
\toprule
 & \textbf{VSI-Bench} & \multicolumn{8}{c}{VSI-Bench task breakdown $\uparrow$} & ScanQA $\uparrow$ & SQA3D $\uparrow$ \\
\cmidrule(lr){2-2}\cmidrule(lr){3-10}\cmidrule(lr){11-11}\cmidrule(l){12-12}
Method & \textbf{Avg.} $\uparrow$ & \shortstack{Obj.\\Count} & \shortstack{Abs.\\Dist.} & \shortstack{Obj.\\Size} & \shortstack{Room\\Size} & \shortstack{Rel.\\Dist.} & \shortstack{Rel.\\Dir.} & \shortstack{Route\\Plan} & \shortstack{Appr.\\Order} & EM & EM \\
\midrule
Full (2,420 tokens) & 43.20 & 59.43 & 38.43 & 57.47 & 17.47 & 54.79 & 32.72 & 32.99 & 52.27 & 31.59 & 49.42 \\
\midrule
VisionZip~\cite{yang2024visionzip} & 39.51 & 58.42 & 37.42 & 54.66 & 8.82 & 47.46 & 34.35 & 30.93 & 44.01 & 29.01 & 47.66 \\
VisPruner~\cite{zhang2024vispruner} & 39.54 & 57.50 & 36.45 & 55.35 & 10.31 & 48.73 & 36.23 & 28.87 & 42.88 & 29.09 & 46.95 \\
V-CAST~\cite{lin2026vcast} & 38.86 & 57.98 & 35.28 & 55.73 & 7.60 & 49.30 & 35.30 & 29.90 & 39.81 & 28.13 & 47.57 \\
SeGPruner~\cite{li2026segpruner} & 40.09 & 59.42 & 38.07 & 54.83 & 10.14 & 46.90 & 36.85 & 29.38 & 45.15 & 28.88 & 47.83 \\
CoVeR~\cite{bui2026cover} & 43.62 & 58.25 & 38.15 & 59.03 & 30.00 & \textbf{50.56} & 36.41 & \textbf{31.44} & 45.15 & 29.43 & 48.03 \\
HiSC-input~\cite{qu2026hisc} & 42.53 & 56.55 & 36.89 & 56.69 & 27.40 & \textbf{50.56} & 33.50 & 30.41 & \textbf{48.22} & 29.13 & 47.49 \\
3DZip~\cite{baek2026threedzip} & 42.06 & 53.91 & 35.97 & 57.89 & 32.47 & 43.38 & 38.56 & 30.41 & 43.85 & 29.95 & 48.56 \\
\midrule
\textbf{\method} & \textbf{\PPVSI} & \textbf{\PPVSIObjCount} & \textbf{\PPVSIAbsDist} & \textbf{\PPVSIObjSize} & \textbf{\PPVSIRoomSize} & \textbf{\PPVSIRelDist} & \textbf{\PPVSIRelDir} & \PPVSIRoutePlan & \PPVSIApprOrder & \textbf{\PPScanQA} & \textbf{\PPSQAThreeD} \\
\bottomrule
\end{tabular*}
\end{table*}

\subsection{Experimental setup and comparisons}
\label{sec:protocol}
\paragraph{Data and inputs.}
We use Qwen3-VL-8B-Instruct~\cite{bai2025qwen3vl}, with 22,577 ScanQA~\cite{azuma2022scanqa} training and 2,972 separate development questions. Evaluation covers spatial reasoning transfer on all 5,130 VSI-Bench~\cite{yang2025vsibench} questions from 288 videos, in-domain QA on 4,675 ScanQA validation questions, and situated QA transfer on 3,519 SQA3D~\cite{ma2023sqa3d} test questions. We use the official eight-task average (Avg.) for VSI-Bench and strict exact match (EM, \%) for ScanQA and SQA3D. All methods share 20 input frames. Training and QA evaluation use measured ScanNet geometry; RGB-only VSI uses LingBot-Map depth and cameras for generic geometry and plane construction.

\paragraph{Implementation and checkpoint selection.}
Unless otherwise stated, the compressor returns 512 of 2,420 visual tokens, and results for the default PlanePruner configuration use the same checkpoint at $\alpha=0.75$. Each view receives an approximately uniform even quota, split equally between retained patches and aggregation anchors. We set $\lambda_a=4$, $\lambda_u=2$, and $\lambda_p=2$. The residual MLP combines 16 appearance, 12 generic-geometry, and 16 plane channels, with hidden width 128. We jointly train the encoder and rank-8 q/v LoRA adapters with $\alpha=1$, using answer-only cross-entropy and AdamW, learning rate $2\times10^{-4}$, effective batch eight and 8,466 updates (three epochs). Checkpoints maximize mean ScanQA development EM at 512 and 1,024 tokens, with earliest epoch breaking ties. The inference scale is selected on the same development split and shared across datasets. Throughout the paper and supplement, higher task scores are better and bold marks the best within each comparison group.

\paragraph{Paired controls.}
Residual-input, aggregation and encoding-placement ablations share initialization, data order and supervision, and evaluate residuals at $\alpha=0.75$. Each variant trains its own weights using the same development selection rule. Residual-input and placement controls also share pooling, representatives and positions. Residual encoders have identical capacity, with unused input channels set to zero; the no-residual control has no encoder. Budget and missing-plane tests retain the default checkpoint and scale. Additional runs, uncertainty estimates and detailed timing protocols are provided in the supplement.

\paragraph{External comparison.}
VisionZip~\cite{yang2024visionzip}, VisPruner~\cite{zhang2024vispruner} and V-CAST~\cite{lin2026vcast} reduce image/video redundancy; SeGPruner~\cite{li2026segpruner} and CoVeR~\cite{bui2026cover} use semantic-geometric selection and spatial coverage; HiSC-input~\cite{qu2026hisc} and 3DZip~\cite{baek2026threedzip} use hierarchical and spatial aggregation. Compression methods share the backbone, views and visual-token cap, excluding text and separators. Baselines share a checkpoint trained with all 2,420 visual tokens (Full-trained), also evaluated without compression as Full; PlanePruner jointly trains its residual and adapters. 3DZip and V-CAST are Qwen ports; HiSC-input is a fixed-budget pre-decoder adaptation without native progressive decoder pruning.

\label{sec:matchedresults}
\paragraph{Spatial reasoning with compact scene representations.}
With the same backbone, 20 views and a 512-token cap, PlanePruner leads the compression baselines on VSI-Bench, ScanQA and SQA3D (Table~\ref{tab:comparison}). Gains are largest on VSI-Bench, where it leads or ties on six of eight tasks, particularly room size, object size and relative direction. It surpasses uncompressed Full's VSI-Bench Avg. using 21.2\% of its visual tokens, suggesting that plane-guided aggregation and joint adaptation concentrate useful spatial evidence.

\subsection{Ablation studies}
\label{sec:ablations}
\paragraph{Answer-supervised compression adaptation.}
For Table~\ref{tab:adaptation}, CoVeR and 3DZip retain their compression rules and use the same Qwen base, paired fresh rank-8 q/v adapters, ScanQA data and order, loss, optimizer, update count and development selection rule as PlanePruner. PlanePruner additionally trains its residual encoder; Table~\ref{tab:ablations} controls for its capacity. Checkpoint identities and full configurations are provided in the supplement. PlanePruner continues to lead on all three benchmarks, with the clearest separation on VSI-Bench. Thus, matched language adaptation does not close the overall VSI-Bench gap.
\begin{table}[!htbp]
\caption{\textbf{Comparison after compression adaptation.} All methods receive the same answer-supervised adapter training while retaining their compression rules. PlanePruner additionally trains its residual encoder.}
\label{tab:adaptation}
\centering\small\setlength{\tabcolsep}{2pt}
\begin{tabular*}{\linewidth}{@{\extracolsep{\fill}}lrrr@{}}
\toprule
Adapted compressor & VSI-Bench$\uparrow$ & ScanQA$\uparrow$ & SQA3D$\uparrow$\\
\midrule
CoVeR~\cite{bui2026cover} & \PPCoVeRAdaptVSI & \PPCoVeRAdaptScanQA & \PPCoVeRAdaptSQAThreeD\\
3DZip~\cite{baek2026threedzip} & \PPZipAdaptVSI & \PPZipAdaptScanQA & \PPZipAdaptSQAThreeD\\
\method & \textbf{\PPVSI} & \textbf{\PPScanQA} & \textbf{\PPSQAThreeD}\\
\bottomrule
\end{tabular*}
\end{table}

\paragraph{Plane information beyond appearance and capacity.}
\label{sec:rankablation}
Table~\ref{tab:ablations} fixes plane-compatible aggregation and varies the encoder inputs. The no-residual control measures language adaptation alone; all residual encoders share architecture and capacity. Adding aligned plane descriptors improves VSI-Bench and SQA3D beyond appearance or generic geometry, including a \PPGainGenericVSI{}-point VSI gain over the latter. The improvement therefore depends on the structural information supplied to the encoder, supporting plane geometry as a useful source of spatial cues beyond additional residual capacity.
\begin{table}[!htbp]
\caption{\textbf{Effect of residual inputs under fixed plane aggregation.} All residual encoders have matched capacity. Generic geometry includes appearance; shuffled planes disrupt patch--surface correspondence.}
\label{tab:ablations}\label{tab:residual}
\centering\small\setlength{\tabcolsep}{2pt}
\begin{tabular*}{\linewidth}{@{\extracolsep{\fill}}lrrr@{}}
\toprule
Residual variant & VSI-Bench $\uparrow$ & ScanQA $\uparrow$ & SQA3D $\uparrow$ \\
\midrule
No residual & \PPNoResidualVSI & \textbf{\PPNoResidualScanQA} & \PPNoResidualSQAThreeD \\
Appearance only & \PPAppearanceVSI & \PPAppearanceScanQA & \PPAppearanceSQAThreeD \\
Generic geometry & \PPGenericVSI & \PPGenericScanQA & \PPGenericSQAThreeD \\
Shuffled planes & \PPShuffledVSI & \PPShuffledScanQA & \PPShuffledSQAThreeD \\
\method & \textbf{\PPVSI} & \PPScanQA & \textbf{\PPSQAThreeD} \\
\bottomrule
\end{tabular*}
\end{table}

\paragraph{Correct local correspondence.}
The shuffled-plane control preserves descriptor values but permutes their assignment to patches within each frame, leaving appearance, generic geometry and pooling unchanged. Correct alignment improves VSI-Bench and SQA3D, showing that the association between a patch and its local surface carries useful information. ScanQA slightly favors shuffled planes and the no-residual control, whereas aligned planes give the strongest spatial transfer. This distinction highlights the role of plane encoding in spatial reasoning beyond in-domain answer accuracy.

\paragraph{Complementarity of aggregation and encoding.}
The four pre-pooling configurations in Table~\ref{tab:xyorthogonal} cross image-space and plane-compatible aggregation with generic-geometry and plane-conditioned encoding, holding representatives, positions and token counts fixed. Plane encoding improves VSI with either aggregation rule, and its benefit is larger with plane-compatible weights, yielding an interaction of \PPInteractionVSI{} points. With plane encoding fixed, plane-compatible aggregation improves all three metrics, and the complete combination performs best. Plane aggregation alone does not improve VSI under generic encoding, emphasizing the complementarity of the two modules: surface structure guides both which features are combined and what geometric information they carry.
\begin{table}[!htbp]\centering\small\setlength{\tabcolsep}{1pt}
\caption{\textbf{Complementarity of aggregation and encoding.} Geometry uses appearance and generic geometry; Plane adds aligned plane descriptors. Pre/Post denotes encoding before/after pooling the same source descriptors.}\label{tab:xyorthogonal}\label{tab:placement}
\begin{tabular*}{\linewidth}{@{\extracolsep{\fill}}lllrrr@{}}\toprule
Pooling & Residual & Position & VSI$\uparrow$ & ScanQA$\uparrow$ & SQA3D$\uparrow$ \\\midrule
Image-space & Geometry & Pre & \PPImageGenericVSI & \PPImageGenericScanQA & \PPImageGenericSQAThreeD \\
Plane & Geometry & Pre & \PPGenericVSI & \PPGenericScanQA & \PPGenericSQAThreeD \\
Image-space & Plane & Pre & \PPImagePlaneVSI & \PPImagePlaneScanQA & \PPImagePlaneSQAThreeD \\
Plane & Plane & Post & \PPPostVSI & \PPPostScanQA & \PPPostSQAThreeD \\
Plane & Plane & Pre (ours) & \textbf{\PPVSI} & \textbf{\PPScanQA} & \textbf{\PPSQAThreeD} \\
\bottomrule\end{tabular*}\end{table}

\paragraph{Encoding before feature mixing.}
The last two rows of Table~\ref{tab:placement} place the same plane-conditioned encoder before or after pooling under the paired protocol. The post-pooling control averages the same source descriptors before encoding, including their patchwise appearance normalization. Pre-pooling encoding achieves higher scores on all three benchmarks, supporting the design in Sec.~\ref{sec:residual}: the nonlinear encoder can combine appearance and surface geometry at each patch before aggregation mixes their features.

\begin{figure}[!t]
\centering
\makebox[\linewidth][l]{\includegraphics[width=0.95\linewidth]{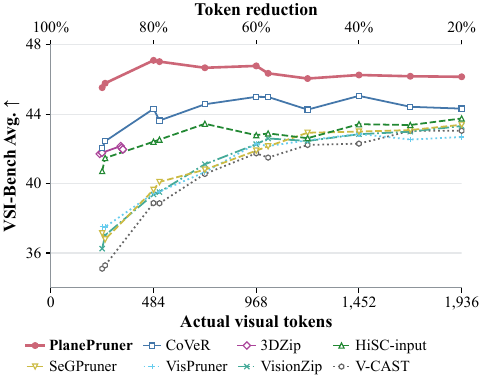}}
\caption{\textbf{Spatial reasoning across compression levels.} Mean realized tokens and reduction from 2,420 inputs are shown for configurations with at least 20\% reduction. Methods retain the 20-view setup and checkpoints of Table~\ref{tab:comparison}; 3DZip saturates near 340 tokens.}
\label{fig:vsibudget}
\end{figure}

\paragraph{Spatial abilities benefiting from the combination.}
The supplementary breakdown shows gains over generic geometry and shuffled planes on six tasks under fixed plane-compatible aggregation. The strongest gains in room size, object size and counting are consistent with surface descriptors supplying spatial-scale cues. The supplementary numerical-answer analysis shows that room-size gains also include more reliable numerical responses, while object-size and counting gains occur without parsing failures. Route planning remains below CoVeR and 3DZip, although aligned plane encoding improves over both generic-geometry and shuffled-plane controls. This task requires tracking position and orientation through sequential movements~\cite{yang2025vsibench}. The remaining gap suggests complementing plane geometry with explicit multi-step reasoning. Relative distance and appearance order remain weaker than the residual-input controls. Appearance order depends on temporal evidence across views, which the current plane-guided aggregation and encoding do not explicitly model.

\begin{figure*}[!t]
\centering
\includegraphics[width=\linewidth]{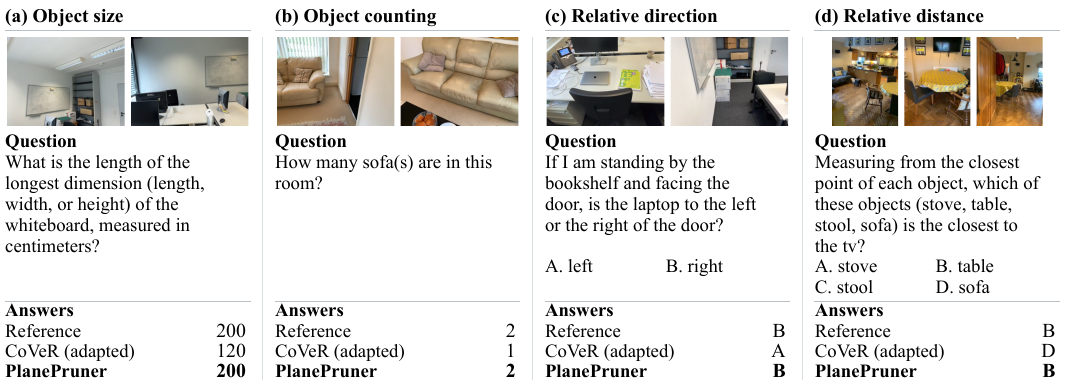}
\caption{\textbf{Qualitative spatial reasoning on VSI-Bench.} Selected questions and verbatim outputs of PlanePruner and compression-adapted CoVeR with the same 20 views and 512-token cap. Reference denotes the dataset answer. Panels (a) and (c) show the same office. These selected successes illustrate task types, not their frequency.}
\label{fig:vsicases}
\end{figure*}

\subsection{Token budgets and inference efficiency}
\paragraph{Cross-budget inference.}
Figure~\ref{fig:vsibudget} compares methods at token reductions of at least 20\%. Each method retains its checkpoint; PlanePruner uses its 512-token-trained weights and fixed residual scale, reconstructing representatives and aggregation weights for each budget. Realized token counts determine the horizontal position, including 3DZip's shorter outputs. PlanePruner maintains an advantage across the displayed range, with strong performance around the default compact budget. Retaining more tokens does not consistently improve VSI, supporting the importance of compressed feature content beyond sequence length. The supplement preserves the wider budget analysis and the QA comparison at 256, 512 and 1,024 tokens.

\paragraph{Efficiency and preprocessing overhead.}
Table~\ref{tab:efficiencymain} compares costs under a common eight-H20 allocation. With scene preparation cached, PlanePruner reduces per-query latency by 48.4\% relative to Full and remains close to CoVeR and 3DZip. Geometry preparation can run offline and be reused across questions. The residual encoder's two linear layers require 2.56 GFLOPs per scene at 2,420 source tokens, excluding geometry and pooling. The supplement details preparation stages, first-use latency, aggregate memory and amortization.
\begin{table}[!htbp]\centering\small
\caption{Efficiency at 20 views (Full: 2,420 tokens; others: 512-token cap). Prep.: one-time scene preparation; Query: cached per-question latency; Peak: maximum per-device memory including preparation. Times are medians over three scenes and three repetitions.}\label{tab:efficiencymain}
\setlength{\tabcolsep}{2pt}
\begin{tabular*}{\linewidth}{@{\extracolsep{\fill}}lrrr@{}}\toprule
Method & Prep. (s) & Query (ms) & Peak (GiB)\\\midrule
Full & 0.60 & 523.2 & 18.57\\\midrule
CoVeR~\cite{bui2026cover} & 4.23 & 233.1 & 27.23\\
3DZip~\cite{baek2026threedzip} & 4.43 & 240.7 & 27.30\\
\method & 14.58 & 270.2 & 32.28\\
\bottomrule\end{tabular*}\end{table}

\subsection{Qualitative and geometry analysis}
\label{sec:analysis}
\paragraph{Qualitative spatial reasoning.}
Figure~\ref{fig:vsicases} compares PlanePruner with compression-adapted CoVeR on identical inputs. PlanePruner correctly estimates object size and count and identifies spatial relations, while CoVeR underestimates the numerical quantities or selects incorrect relations. The supplement provides case-selection details and a shared-anchor visualization of how plane guidance changes aggregation support.

\paragraph{Robustness to missing plane observations.}
\label{sec:geosources}
Plane estimates may be incomplete at inference. To test robustness, we mask plane inputs in half or all frames while keeping the trained model, appearance and generic geometry fixed. Supplementary results show only mild VSI degradation and small QA changes, indicating that PlanePruner tolerates missing plane observations without retraining.

\section{Discussion and limitations}
\label{sec:discussion}

PlanePruner relies on fitted planes, which may miss small or nonplanar details. Its fixed per-frame token quotas also leave adaptive cross-view allocation unexplored. Our evaluation focuses on indoor scenes; generalization to outdoor environments and irregular natural objects remains to be established. Future work will explore adaptive geometry--appearance fusion and content-dependent token allocation to extend the benefits across scenes and reasoning tasks.

\section{Conclusion}
PlanePruner combines plane-compatible aggregation with pre-pooling, plane-conditioned enhancement to construct compact, reusable scene representations for 3D spatial reasoning. Under a common backbone and visual-token cap, it outperforms the compared compression methods on VSI-Bench, ScanQA and SQA3D. Component controls support the complementary roles of aggregation and aligned surface encoding, and the value of enhancement before pooling. Gains in spatial scale estimation and counting highlight surface-aware content as a complement to representative coverage.

\FloatBarrier
\let\originalbibsection\bibsection
\renewcommand{\bibsection}{\originalbibsection\pdfbookmark[1]{References}{references}}
\clearpage
\appendix
\setcounter{table}{0}
\setcounter{figure}{0}
\setcounter{equation}{0}
\renewcommand{\thetable}{S\arabic{table}}
\renewcommand{\thefigure}{S\arabic{figure}}
\renewcommand{\theequation}{S\arabic{equation}}
\renewcommand{\theHtable}{supp.\arabic{table}}
\renewcommand{\theHfigure}{supp.\arabic{figure}}
\renewcommand{\theHequation}{supp.\arabic{equation}}
\raggedbottom
\twocolumn[{\centering\Large\bfseries Supplementary Material\par\vspace{1em}}]
\pdfbookmark[1]{Supplementary Material}{supplement}
\paragraph{Reading guide.}
The supplement covers plane construction (Sec.~\ref{sec:suppinputs}), training and evaluation (Sec.~\ref{sec:suppimplementation}), additional results (Sec.~\ref{sec:suppresults}), visual examples (Sec.~\ref{sec:suppqualitative}) and efficiency (Sec.~\ref{sec:suppefficiency}). Supplementary figures, tables and equations carry the prefix~S.

Unless noted, we use the main-paper checkpoint, 20 views, a 512-token cap and $\alpha=0.75$. RGB-D completion is a geometry control. VSI-Bench uses LingBot-Map with RGB input.

\section{Inputs and surface construction}
\label{sec:suppinputs}
\subsection{RGB-D alignment and token interface}
For the ScanNet~\cite{dai2017scannet} sensor protocol, RGB images use bicubic short-edge resizing and integer center cropping to $352\times352$. Plane-boundary processing uses $320\times320$ RGB, while geometry is represented on a $518\times518$ raster. Let $K_c$ and $K_d$ be the native color and depth camera intrinsic matrices, $T$ the pixel-center resize/crop transform, and $S$ the 352-to-518 transform. The transformed color intrinsics, denoted $K'$, are $K'=STK_c$. Multiplying a homogeneous target-pixel coordinate by $K_d(K')^{-1}$ gives its native depth coordinate. Each scalar coordinate $x$ is rounded with $\lfloor x+0.5\rfloor$. The Raw input uses the nearest measured depth value. Invalid and out-of-field samples remain zero. The inputs have coincident color/depth extrinsics.

Each frame yields an $11\times11$ visual-token grid after the backbone merger. The main features and three DeepStack streams share this grid and the same compression map. Original frame order is retained. Text and image separators are preserved and excluded from the patch-token budget. A fixed input template places the images before the question; reuse of position metadata assumes this unchanged template and frame layout.

\subsection{RGB-only geometry on VSI-Bench}
On VSI-Bench~\cite{yang2025vsibench} we sample 20 frames uniformly with inclusive endpoints, letterbox the full field of view onto a $518^2$ raster, and use the same images at $352^2$ for answering. LingBot-Map~\cite{chen2026lingbotmap} runs in streaming mode with eight scale frames and a keyframe interval of one. We retain predicted depth along the camera optical axis, intrinsics and inverse camera extrinsics. We project rotations to the nearest proper orthogonal matrix and clear padding, nonpositive and nonfinite depths. Plane fitting uses these depths in model units. Descriptor normalization uses the first camera frame and the scene's median positive depth. This route uses neither sensor depth nor sensor poses, including for the 88 ScanNet videos within the full set (the other 200 comprise 150 ARKitScenes and 50 ScanNet++ videos). Each scene's geometry is bound to the sampled images and the Map checkpoint. Generic descriptors are computed from the original Map depth and cameras and preserved by the plane-input loader. Patch-to-plane area fractions and structural descriptors use the same depth with fitted surfaces. Thus, a Raw generic descriptor on VSI uses the unchanged Map-derived geometry. VSI-Bench reports the mean of eight task scores; sensor-assisted ScanQA/SQA3D use exact match.

\subsection{Plane fitting and boundary refinement}
The frozen extractor combines dominant-plane fitting, valid-support refinement, and SAM-assisted subdivision. Local normals use smoothed 3D coordinates; fitting uses the valid input points for each source. Proposals combine local tangent estimates and point triples, followed by residual, normal-angle, and connected-component tests. Interior completion requires valid depth and consistent surrounding support. Appearance edges, SAM masks, and local seam prompts refine surface parts while preserving supported pixels. Table~\ref{tab:geom} specifies the Raw input and the shared extractor.
\begin{table*}[!t]
\caption{Raw RGB-D preprocessing and frozen plane-extraction settings for task-evaluation caches. Section~\ref{sec:suppefficiency} describes the parallel implementation used for timing.}
\label{tab:geom}
\centering\small
\begin{tabular}{@{}p{0.25\textwidth}p{0.70\textwidth}@{}}
\toprule
Field & Frozen value \\
\midrule
Detector & Plane fitting, support completion, SAM-assisted boundary refinement \\
RGB / geometry & 352 x 352 encoder RGB; 320 x 320 detector RGB; 518 x 518 geometry \\
Raw depth & Nearest native measured sample, holes retained \\
Fit tolerance & 0.015 times median valid depth; RNG seed 42 \\
Plane proposals & At most 24 rounds; sample up to 7,000 points; 160 tangents + 160 triples \\
Normal gates & 28 degrees for proposal fitting; 32 degrees for support; 35 degrees for closing \\
Component / fit & At least 800 pixels per component; RMS at most 0.75 times tolerance \\
Normal estimation / closing & 9 x 9 Gaussian (sigma 2) for normals only; 5 x 5 morphological closing \\
Interior support & At least 0.95 valid and residual-supported fractions; ring dominance 0.90 \\
Region merging & Gap 4 pixels; normal 5 degrees; center 0.35 and RMS 0.60 times tolerance \\
Appearance boundaries & Canny 30/70; minimum core 30; Lab contrast 12; growth at most 7 pixels \\
SAM checkpoint & SAM2.1 Hiera Tiny; configs/sam2.1/sam2.1\_hiera\_t.yaml; CPU execution \\
SAM automatic masks & 16 x 16 point grid + RGB proposal centers; predicted IoU 0.80; stability 0.90 \\
SAM additional settings & NMS 0.7; zero crop layers; batch 16 points; postprocessing disabled \\
Seam prompts & At most 64 strips; one positive + two negative points; local crop \\
Seam acceptance & IoU 0.80; stability 0.90; overlap 0.60; negative-point / crop-edge checks \\
Support postconditions & No invalid-depth assignments; retain previously supported pixels \\
Membership & Area average of each final surface mask to 11 x 11; unknown mass remains zero \\
\bottomrule
\end{tabular}
\end{table*}

Surface masks are area-averaged onto the token grid. For source patch $i$ in frame $f$, let $K_f$ be the number of fitted planes and let $p_{ik}$ be the fraction of its image area covered by local plane $k\in\{1,\ldots,K_f\}$. The vector $p_i=(p_{i1},\ldots,p_{iK_f})^\top$ contains these fractions. A boundary patch can overlap several planes, and unsupported pixels contribute zero; the fractions need not sum to one. Plane IDs are local to each frame and their numerical names have no geometric significance. A token's generic geometry center is the area-weighted mean of its valid back-projected points. The residual descriptors use the first selected camera's coordinate system and divide positions by the median positive depth across the selected views (20 by default). The valid-depth fraction is a separate channel.

\subsection{Geometry completion and plane-quality evaluation}
\label{sec:suppgeometryqa}
LingBot-Depth is evaluated here as an auxiliary RGB-D completion control, using masked sensor depth and calibrated intrinsics. The RGB-only VSI pipeline uses LingBot-Map to estimate depth and cameras directly from the answering views. Map-derived geometry supports the reported spatial-reasoning gains, while adding a depth-completion model would introduce another inference stage. We therefore retain LingBot-Map as the default and evaluate completion and fitted-plane quality separately below.

\paragraph{RGB-D completion.}
Both geometry estimators use the same center-cropped RGB images. We bilinearly upsample the $352^2$ RGB image to the registered $518^2$ sensor grid. LingBot-Depth~\cite{tan2026lingbotdepth} receives this image, masked metric depth and intrinsics normalized by the raster width and height. Its output mask is active. Valid predictions are finite and between 0.2 and 8~m. The input and output masks are distinct. Artificially hidden measurements are withheld from Depth and from Map scale fitting. For downstream plane construction, all originally observed sensor depths are restored; the completion and plane-quality evaluations keep the held-out depths masked. The Depth checkpoint has SHA-256 prefix \textnormal{b60cf27ddbd0e51e} and upstream commit \textnormal{f3a237e4}. Map uses \textnormal{ee665103348e07e6} at \textnormal{b9dd1b1d}.

\paragraph{Sensor-assisted Map and Joint.}
Let $K_{\rm Map}$ and $K_{\rm sensor}$ be the Map and sensor camera intrinsic matrices. For sensor pixel $u$, let $\tilde u$ be its homogeneous coordinate vector. We sample Map depth and confidence by nearest neighbor at $K_{\rm Map} K_{\rm sensor}^{-1}\tilde u$ after homogeneous division. Outside the projected field, Map supplies no value. To estimate one scene scale, we exclude withheld measurements and use reliable neighborhoods with confidence at least 1.5, depths in $[0.2,8]$~m and a $3\times3$ measured span at most 0.08~m. We take every fourth valid log sensor-to-Map depth ratio. At least ten frames must each supply 512 sampled ratios. The scene scale is the exponential of the median of the per-frame medians. A frame must have at least 60\% of its ratios within a factor of 1.15 of that scale and median relative deviation at most 0.12. Otherwise Map supplies no fill in that frame. Joint also requires a valid Depth proposal $d$ and registered Map depth $m$ satisfying $|d-m|\leq\max(0.06,0.06\min(d,m))$ in meters. Original valid measurements are retained unchanged; rejected holes remain unknown. Each source stores separate masks for measurements, accepted additions and unknown pixels. Valid depth can support plane fitting, but only pixels surviving the common plane detector contribute to a patch's plane-coverage fractions.

\paragraph{Coverage and a withheld reference.}
In each frame, 18 deterministic $16\times16$ tiles are drawn without observing depth. Valid sensor samples in their union are hidden. On 32 training scenes, Depth-fill, Map-fill and Joint fill 92.60\%, 73.45\% and 39.21\% of natural holes. All 58 development scenes are disjoint from this cohort. Of all withheld dev pixels, the proportions predicted within 5~cm are 97.00\%, 48.25\% and 71.92\%, respectively. Pixels without predictions count as unsuccessful completions. Conditional errors in Table~\ref{tab:geosources} use only the pixels each method predicts. Natural holes have no target-view sensor measurement.
\begin{table}[!htbp]
\caption{RGB-D geometry on 58 development scenes (1,160 views). Natural fill is the fraction of 23,503,055 true hole pixels receiving depth. On 4,943,222 withheld sensor pixels we report prediction coverage and mean absolute error (MAE) over predictions. Bold marks the highest coverage. MAE is conditional on each source's predicted pixels.}
\label{tab:geosources}
\centering\small
\begin{tabular}{@{}lrrr@{}}
\toprule
Source & Fill (\%) $\uparrow$ & Hidden (\%) $\uparrow$ & MAE (mm) $\downarrow$ \\
\midrule
Raw & 0 & 0 & --- \\
Depth-fill & \textbf{94.67} & \textbf{99.96} & 12.85 \\
Map-fill & 73.88 & 91.60 & 80.48 \\
Joint & 42.75 & 73.27 & 9.97 \\
\bottomrule
\end{tabular}
\end{table}

Joint accepts a subset of Depth-fill proposals. Its lower conditional error is measured on that selected subset; on common accepted pixels, the depth values are identical. We therefore report both coverage and fitted-plane error on common support.

\paragraph{Fitted-plane check.}
We intersect the camera ray with the plane fitted to each labeled support and compare the resulting camera depth to the withheld measurement. We evaluate the most hole-rich view of each of eight prespecified dev scenes, with 28,248 hidden sensor pixels in total. Table~\ref{tab:blindplanes} restricts each comparison to pixels where all three rules return a plane. Depth-fill has lower error than Joint, particularly at measured discontinuities. Edges are defined by RGB Canny responses or a $5\times5$ measured depth span exceeding the larger of 0.08~m and 6\% of the local minimum.
\begin{datablock}
\caption{Mean absolute fitted-plane depth error (mm) at shared, withheld sensor pixels in eight independent development scenes. The second row restricts the first to an edge mask. Bold marks the lowest error on each identical pixel set.}
\label{tab:blindplanes}
\centering\small
\begin{tabular}{@{}lrrrr@{}}
\toprule
Support & Pixels & Depth-fill & Map-fill & Joint \\
\midrule
Common & 5,205 & \textbf{14.75} & 29.27 & 17.27 \\
Common edge & 297 & \textbf{28.36} & 89.18 & 53.36 \\
\bottomrule
\end{tabular}
\end{datablock}

The boundary example uses an EmbodiedScan~\cite{wang2024embodiedscan} box to select a table neighborhood, then uses measured depth to define jumps. Eligible pixels lie three pixels apart, have two valid sensor depths with at least one value withheld, and differ by more than the larger of 0.08~m and 6\% of the smaller depth. Of 246 such pairs in that view, Depth-fill labels both sides of 109 and crosses 106 with one plane. Map-fill labels 44 and crosses 43. Raw and Joint abstain on at least one side of every pair. The separate backpack example has 133 eligible pairs, and every method abstains on at least one side of each. The boxes localize the checks without providing pixel-level semantic boundaries.

\paragraph{Other views as a reference.}
On eight prespecified dev scenes we select the most hole-rich view in each 20-view sequence and reproject measurements from its four nearest other views, excluding their withheld pixels. A reference requires two visible depths agreeing within the larger of 0.06~m and 6\% of the nearer depth. Across 25,485 true holes with such a reference, prediction coverage is 99.18\%, 96.90\% and 87.29\% for Depth-fill, Map-fill and Joint. On each method's covered pixels, corresponding mean absolute discrepancies are 182.12, 159.56 and 126.76~mm. This comparison tests agreement with other observations and depends on pose registration and visibility. Joint selects a subset of the same Depth estimates.

\begin{figure*}[t]
\centering
\includegraphics[width=\linewidth]{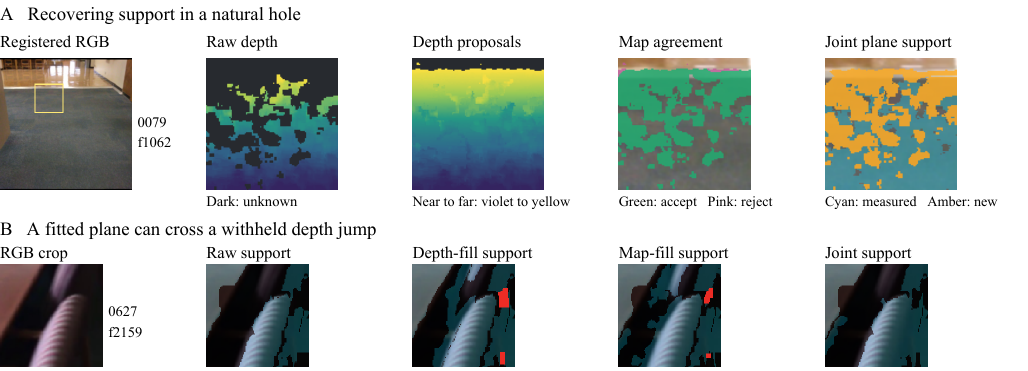}
\caption{(A) Scene 0079, frame 1062. The marked crop follows an actual floor gap from missing measurements through the Map check to final Joint plane support. (B) Scene 0627, frame 2159. Red marks where one fitted plane crosses a withheld sensor-depth jump. Cyan denotes fitted support, dark pixels denote abstention. Depth-fill crosses 106 of the 109 jump pairs it labels on both sides. Joint abstains on at least one side of every eligible pair. Both panels use the same RGB view across their respective columns.}
\label{fig:geometrypairs}
\end{figure*}

\paragraph{Visual support changes.}
Figure~\ref{fig:geometrypairs} shows completed support and boundary erosion on the same recorded views. The crops distinguish original holes, Depth proposals, Map agreement and the final fitted support.

\section{Implementation and training}
\label{sec:suppimplementation}
\subsection{Main residual model}
Let $F$ be the number of views, $N$ the source-token count, $D$ the feature dimension, and $B$ the output token budget. Our Qwen3-VL configuration produces 121 main-stream tokens per frame with $D=4096$, together with three auxiliary DeepStack streams. Thus $N=121F$; the default 20-view setting contains 2,420 source tokens and uses $B=512$.

The main model uses fixed-anchor aggregation and a residual encoder with input, hidden, and output dimensions $44\!\to\!128\!\to\!4096$. The residual is a learned feature update added before pooling. Layer-normalized main features are averaged over 16 contiguous channel groups to form the appearance input. Concatenating 16 appearance, 12 generic-geometry and 16 plane channels gives the 44-dimensional residual input. Let $X\in\mathbb R^{N\times D}$ stack the original main features and $H\in\mathbb R^{N\times44}$ stack these encoder inputs. Denote the residual encoder by $f_\theta$, with trainable parameters $\theta$; on a matrix it acts row by row. The down projection includes bias; the up projection does not and is initialized to zero. The residual is evaluated in 32-bit floating point (FP32) and cast to the visual feature dtype before addition. Let $\alpha$ denote its scalar gain: training uses $\alpha=1$ and default inference uses $\alpha=0.75$. Pooling weights are constructed from original frozen features under no-gradient evaluation. The update does not affect DeepStack source features, anchors, assignment weights or rotary positions. All residual-encoder variants have 530,048 parameters; inactive input slots are zero rather than removed. The no-residual control omits this encoder.

The 12 generic descriptors comprise 3D center, 3D extent, valid-depth fraction, depth mean, standard deviation, minimum and maximum, and mean radial distance. Coordinates use the first selected camera frame and the median positive scene depth as scale. Each segment with at least 64 valid pixels is fitted using centered singular value decomposition (SVD), with at most 4,096 deterministically sampled points. Let $n=(n_x,n_y,n_z)^\top$ be a plane's unit normal and $d$ its signed offset. The nine plane channels are $(n_x^2,n_y^2,n_z^2,n_xn_y,n_xn_z,n_yn_z,-dn_x,-dn_y,-dn_z)$. They are sign-invariant: representing the same plane by $(-n,-d)$ leaves them unchanged. Patch descriptors mix these channels by pixel-area overlap with fitted segments and normalize by fitted coverage.

The seven coverage and fitting-quality channels are fitted coverage, dominant fraction, normalized mixture entropy, fit confidence, root-mean-square (RMS) fitting error, valid-but-unpartitioned fraction and normalized mixture count. Entropy divides by $\log121$, and the count is clipped at 121 and divided by 121. The plane fit uses a tolerance of 0.015 times median valid frame depth divided by scene scale. Confidence is the fraction of residuals within tolerance multiplied by $\exp(-\mathrm{RMS}/\mathrm{tolerance})$. Unknown geometric entries are zero; no depth interpolation is introduced in the Raw route. Generic features retain valid measurements even when no fitted segment supports them.

The shuffled residual control cyclically shifts all 121 patch rows within each frame by a deterministic nonzero offset derived from seed, scene and raw-frame identity. It permutes only the 16 plane descriptors. Generic coordinates, appearances, positions and the real-plane pooling matrix remain unchanged.

Rank-8 low-rank adaptation (LoRA) of the query and value projections uses scale 16 and 3,833,856 parameters. Together with the residual, 4,363,904 parameters are optimized. AdamW uses learning rate $2\times10^{-4}$ for both parameter groups, moment coefficients $(\beta_1,\beta_2)=(0.9,0.999)$, epsilon $10^{-8}$, zero weight decay, gradient clipping at one and a constant schedule. Batch eight is distributed over eight workers. Three epochs comprise 2,822 updates each. The residual initializes in an isolated random-number context so that adding it does not alter paired LoRA initialization or data order. Within each training run, checkpoint selection uses ScanQA development exact match (EM) averaged over 512 and 1,024 tokens, breaking ties at the earliest epoch. Default final scoring uses 512 tokens and one common residual scale across datasets.

\paragraph{Gradient through fixed aggregation.}
Let $W\in\mathbb R^{B\times N}$ be the fixed aggregation matrix, $\Delta X\in\mathbb R^{N\times D}$ the source-feature updates, $Z\in\mathbb R^{B\times D}$ the compressed features, and $\mathcal L_{\rm QA}$ the answer cross-entropy loss. For fixed gain $\alpha$, the chain rule gives
\begin{equation}
\frac{\partial\mathcal L_{\rm QA}}{\partial\Delta X}
=\alpha W^\top\frac{\partial\mathcal L_{\rm QA}}{\partial Z}.
\label{eq:residualgradient}
\end{equation}
During training the factor is one. Answer sensitivity therefore reaches source features through their fixed contributions to the outputs. Training adjusts the residual encoder and language adapters, while the representative-selection and pooling operations receive no parameter updates. Questions determine the training loss but are not inputs to the residual encoder. The resulting scene representation therefore supports multiple questions using the same visual evidence.

\subsection{Fixed representative pooling}
The aggregation coefficients for appearance similarity, squared image distance, and shared plane coverage are $\lambda_a=4$, $\lambda_u=2$, and $\lambda_p=2$, respectively. At 20 views and $B=512$, the per-frame quotas repeat $(24,26,26,26,26)$ four times. These settings are shared by the residual-input controls.

For the fixed rule, half the output slots in each frame are retained patches and half are anchors. For an even compressed budget $B<N$, let $h=\lfloor B/(2F)\rfloor$ and $r=B/2-Fh$. Frame $t$, indexed from one, receives $2[h+\lfloor tr/F\rfloor-\lfloor(t-1)r/F\rfloor]$ slots. The first retained patch is farthest from the mean normalized appearance feature. Subsequent choices maximize their minimum cosine distance to the retained set. The first anchor is the lowest-index remaining patch, and subsequent anchors use farthest-point sampling in normalized image coordinates. The soft assignment over anchors is normalized once per source. Each anchor divides its accumulated weights by their sum to form the pooling row. The same representatives and source assignment procedure are used in Image-space and PlanePruner. At $B=N$, compression is bypassed: all source tokens retain their original order and positions, while the trained residual update remains active. Equivalently, $W=I_N$, the $N\times N$ identity matrix; the even-quota rule does not apply at this uncompressed endpoint.

\subsection{Data partitions and evaluation}
Training uses 22,577 ScanQA questions, with 2,972 separate development questions. The sensor-geometry QA pipeline covers 504 training, 58 development and 102 final scene recordings. Final evaluation uses 4,675 ScanQA validation questions and 3,519 SQA3D test questions. Both QA tasks use greedy decoding (one beam, at most 512 generated tokens) and strict answer exact match. All default comparisons use 20 views and exclude text and separator positions from the visual-token budget.

VSI-Bench evaluates all 5,130 questions from 288 videos. Twenty frames are sampled uniformly with both endpoints included and nearest-even integer rounding. The same selected images supply the geometry and answering views. Greedy decoding allows at most 16 new tokens. The official overall score equally weights eight task scores; relative direction first averages its easy, medium and hard bins. VSI scores do not select the saved update within a training run. Section~\ref{sec:scaling} describes scale selection and the reported training instance.

\paragraph{Scene separation.}
Our downstream training, internal-development and final-QA splits are disjoint at both recording and physical ScanNet-location levels. None of the 88 ScanNet videos in VSI-Bench overlaps training or internal development, including different scans of the same location.

\subsection{Comparison protocol}
The frozen comparison in main-paper Table~\ref{tab:comparison} uses a common Full-trained Qwen3-VL-8B-Instruct checkpoint for the external compressors. PlanePruner uses its jointly trained residual encoder and language adapters. All methods share input views, evaluation questions and the visual-token upper bound. CoVeR and 3DZip additionally receive matched answer-supervised adaptation in main-paper Table~\ref{tab:adaptation}; Sec.~\ref{sec:suppmatched} specifies this control. Full-input and alternative-budget references are reported separately in Sec.~\ref{sec:suppreferences}.

3DZip and V-CAST are Qwen ports. HiSC-input is a fixed-budget, pre-decoder adaptation without HiSC's native progressive decoder pruning. Thus the shared-backbone comparisons evaluate these specified implementations, not the original methods under their different backbone and sequence-length protocols. Variable-length outputs are evaluated on the complete question sets, without filtering to examples that reach the budget cap.

\section{Additional experimental results}
\label{sec:suppresults}
The following analyses extend main-paper Tables~\ref{tab:comparison}--\ref{tab:xyorthogonal} while retaining their reported configurations. Matched adaptation and component controls examine the two plane-based modules; budget, view-count and missing-plane tests examine inference changes without retraining. Repeated training and residual-strength analyses are reported separately from the default configuration.
\subsection{Matched compression adaptation}
\label{sec:suppmatched}
The main comparison evaluates complete compression systems. The adaptation ablation retains CoVeR's or 3DZip's compression rule but trains fresh language adapters from the same underlying Qwen3-VL initialization as PlanePruner. Both baselines use seed 20261023, rank-8 query/value LoRA with scale 16, the same training examples and data order, answer-token cross-entropy without distillation, learning rate $2\times10^{-4}$, effective batch eight and 8,466 updates. The two-budget development rule selects update 5,644 for each. PlanePruner's fixed inference scale and reported training run are described in Sec.~\ref{sec:scaling}.

Each adapted baseline trains 3,833,856 language-adapter parameters. PlanePruner additionally trains 530,048 residual parameters. The within-cap output lengths remain those of the original compression strategies: CoVeR returns 512 tokens, whereas 3DZip uses 399--512 on QA and 71--512 on VSI. The question-weighted VSI mean is 332.30, while the unweighted video mean is 302.50. We evaluate the complete question sets with these native output lengths. Main-paper Tables~\ref{tab:comparison} and~\ref{tab:adaptation} report the frozen-compressor and matched-adaptation comparisons, respectively.

\subsection{Pre- versus post-pooling encoding}
\label{sec:suppplacement}
The two placements use the same representative positions, row-normalized aggregation map, source descriptors and $44\to128\to4096$ residual network. In both, patchwise layer normalization and the contiguous-channel appearance averages are computed from the original source features. The post-pooling control then computes $WH$ in float32 and applies the same bottleneck architecture, giving $WX+\alpha f_\theta(WH)$; it neither normalizes pooled visual features to reconstruct appearance nor recomputes geometric descriptors. The pre-pooling model computes $WX+\alpha Wf_\theta(H)$. Main-stream residual injection, three unchanged DeepStack feature streams, original representative rotary positions and answer supervision are otherwise shared.

The control uses paired fresh initialization and data order, the same update count and optimizer settings, unit residual scale during training, and $\alpha=0.75$ for final evaluation. Its own development-selected checkpoint is update 5,644.
The last two rows of main-paper Table~\ref{tab:xyorthogonal} report this comparison, reusing the same default model as the aggregation--encoding study.

Pre-pooling encoding yields higher point estimates on all three benchmarks, consistent with local descriptor combinations affecting source features before averaging. Table~\ref{tab:placementci} reports a post-hoc paired analysis with 10,000 bootstrap samples: QA resamples physical scenes (71 ScanQA and 67 SQA3D), and VSI resamples 288 videos while preserving its eight-task aggregation and nested direction bins. These intervals quantify evaluation-set uncertainty conditional on the two trained instances.
\begin{table}[!htbp]\centering\small
\caption{\textbf{Pre-pooling minus post-pooling.} Percentage-point differences and paired 95\% bootstrap intervals, conditional on the two trained instances.}\label{tab:placementci}
\setlength{\tabcolsep}{3pt}
\begin{tabular*}{\linewidth}{@{\extracolsep{\fill}}lrr@{}}\toprule
Dataset & Difference$\uparrow$ & 95\% interval\\\midrule
VSI-Bench & +1.05 & $[-0.16, 2.25]$\\
ScanQA & +0.26 & $[-0.58, 1.05]$\\
SQA3D & +0.28 & $[-0.77, 1.27]$\\
\bottomrule\end{tabular*}\end{table}
\subsection{Uncompressed and alternative-budget references}
\label{sec:suppreferences}
Full is the uncompressed reference from the shared frozen checkpoint in main-paper Table~\ref{tab:comparison}. Table~\ref{tab:additionalreferences} reports settings outside the main 512-token pre-decoder comparison. PureVoxel uses 487--537 tokens on QA (question-weighted means 509.83 on ScanQA and 512.76 on SQA3D) and a mean of 512.70 on VSI, so it can exceed the cap; FastV starts language decoding with all 2,420 visual tokens before pruning to 512. These results are reported separately from the main input-compression comparison.
\begin{table}[!tbp]
\caption{\textbf{Additional system references on Qwen3-VL, 20 views.} Both rows use the same frozen checkpoint as the main comparison. PureVoxel may exceed the 512-token cap, and FastV prunes within the decoder. Full is reported in main-paper Table~\ref{tab:comparison}.}
\label{tab:additionalreferences}
\centering\small\setlength{\tabcolsep}{2pt}
\begin{tabular*}{\linewidth}{@{\extracolsep{\fill}}lrrr@{}}
\toprule
Method (visual tokens) & VSI-Bench $\uparrow$ & ScanQA $\uparrow$ & SQA3D $\uparrow$ \\
\midrule
PureVoxel (487--537) & 43.76 & 29.13 & 48.62 \\
FastV~\cite{chen2024fastv} (2,420 $\to$ 512) & 39.01 & 28.68 & 47.88 \\
\bottomrule
\end{tabular*}
\end{table}
\subsection{Default-scale controls}
All default-scale controls use training seed 20261023, unit gain during answer-supervised training, and fixed inference scale $\alpha=0.75$. The appearance-only, generic-geometry, image-space/generic and image-space/plane encoders select update 5,644; the shuffled-plane encoder selects update 2,822. Each has its own trained residual and language adapters, selected by the same two-budget ScanQA development rule. The complete model reuses the reporting checkpoint at update 5,644. The no-residual model also selects update 5,644; its absence of a residual makes its scores independent of $\alpha$.
The residual-input results are in main-paper Table~\ref{tab:ablations}.
The four pre-pooling rows in main-paper Table~\ref{tab:xyorthogonal} form the aggregation--encoding study; its post-pooling row supplies the strict placement control from Sec.~\ref{sec:suppplacement}. Both contrasts share one complete-method row.

The default-scale four-cell interaction is $+\PPInteractionScanQA/+\PPInteractionSQAThreeD/+\PPInteractionVSI{}$ points on ScanQA/SQA3D/VSI. Within image-space pooling, plane encoding changes these scores by $+\PPImageEncodingGainScanQA/+\PPImageEncodingGainSQAThreeD/+\PPImageEncodingGainVSI{}$. The complete method leads all three columns within the four-cell study. Table~\ref{tab:residualtasks} reports additional residual-input comparisons and the VSI task breakdown. In the wider residual-input study, No residual and Shuffled planes score higher on ScanQA. Aligned plane descriptors improve six of eight VSI tasks over both the generic-geometry and shuffled-plane controls; the exceptions are relative distance and appearance order.

\paragraph{Fitted planes versus local normals.}
To compare fitted-plane descriptors with local orientation, we retain the same plane-compatible aggregation and replace the 16 plane-input channels with six sign-invariant components of the normal outer product and one validity indicator, leaving nine channels zero. Normals are estimated from neighboring patch centers within each view, using the same generic 3D coordinates. Appearance, generic geometry, encoder capacity and the paired training protocol remain unchanged; the same development rule selects update 5,644. Local normals improve over generic geometry on all three benchmarks, while fitted-plane descriptors provide a further 5.11-point gain on VSI-Bench and higher QA scores (Table~\ref{tab:residualtasks}). Under the same aggregation rule, encoding plane orientation, position, and fitting quality improves performance over local-normal encoding.
\begin{table}[!htbp]\centering\small
\caption{\textbf{Residual-input controls with fixed plane aggregation.} (a) Benchmark scores and (b) VSI task scores under the same training protocol. Local normals extend the controls in main-paper Table~\ref{tab:ablations}. Direction averages three difficulty bins; bold marks the best score in each comparison.}\label{tab:residualtasks}
\setlength{\tabcolsep}{2pt}
\begin{tabular*}{\linewidth}{@{\extracolsep{\fill}}lrrr@{}}
\multicolumn{4}{@{}l}{\textbf{(a) Benchmark scores}}\\[2pt]
\toprule
Residual input & VSI$\uparrow$ & ScanQA$\uparrow$ & SQA3D$\uparrow$\\\midrule
Generic geometry & \PPGenericVSI & \PPGenericScanQA & \PPGenericSQAThreeD\\
Local normals & 41.91 & 29.73 & 47.71\\
Shuffled planes & \PPShuffledVSI & \textbf{\PPShuffledScanQA} & \PPShuffledSQAThreeD\\
PlanePruner & \textbf{\PPVSI} & \PPScanQA & \textbf{\PPSQAThreeD}\\
\bottomrule\end{tabular*}
\par\medskip
\begin{tabular*}{\linewidth}{@{\extracolsep{\fill}}lrrrr@{}}
\multicolumn{5}{@{}l}{\textbf{(b) VSI-Bench task scores}}\\[2pt]
\toprule
Task score $\uparrow$ & \shortstack{Generic\\geometry} & \shortstack{Local\\normals} & \shortstack{Shuffled\\planes} & PlanePruner \\\midrule
Counting & 55.82 & 54.05 & 57.20 & \textbf{60.37} \\
Abs. distance & 36.87 & \textbf{40.10} & 37.49 & 40.02 \\
Object size & 57.30 & 60.22 & 57.26 & \textbf{64.09} \\
Room size & 3.26 & 21.84 & 21.18 & \textbf{41.74} \\
Rel. distance & \textbf{50.85} & 50.28 & 50.70 & 50.56 \\
Direction & 44.36 & 35.36 & 46.01 & \textbf{46.89} \\
Route planning & 24.74 & 24.23 & 25.26 & \textbf{27.32} \\
Appearance order & 48.06 & \textbf{49.19} & 48.38 & 45.15 \\
\bottomrule\end{tabular*}\end{table}

Section~\ref{sec:suppdefaultbudget} reports inference-budget transfer for the same default model. Table~\ref{tab:defaultvsici} gives default-scale paired-video intervals. Section~\ref{sec:suppreplication} summarizes repeated training at unit scale separately from these default-scale results.
\subsection{Inference-budget generalization}
\label{sec:suppdefaultbudget}
Table~\ref{tab:gr20budget} complements the main-paper VSI-Bench curve with ScanQA and SQA3D results. Each method uses one fixed checkpoint across inference caps. PlanePruner retains the default weights trained at 512 tokens and evaluates at $\alpha=0.75$; the external methods retain the common Full-trained checkpoint, without additional compression adaptation.
\begin{table}[!htbp]\centering\small
\caption{\textbf{Generalization across inference token caps without retraining.} All settings use 20 views. CoVeR and 3DZip retain the shared Full-trained checkpoint; PlanePruner retains its 512-token-trained checkpoint at $\alpha=0.75$. Caps are upper bounds, not guaranteed realized lengths.}\label{tab:gr20budget}
\setlength{\tabcolsep}{2pt}
\begin{tabular*}{\linewidth}{@{\extracolsep{\fill}}rlrrr@{}}
\toprule
Cap & Method & VSI-Bench $\uparrow$ & ScanQA $\uparrow$ & SQA3D $\uparrow$ \\
\midrule
256 & CoVeR~\cite{bui2026cover} & 42.43 & 26.91 & 46.77 \\
 & 3DZip~\cite{baek2026threedzip} & 41.77 & \textbf{28.90} & 47.49 \\
 & \method & \textbf{\PPLowVSI} & \PPLowScanQA & \textbf{\PPLowSQAThreeD} \\
\midrule
512 & CoVeR~\cite{bui2026cover} & 43.62 & 29.43 & 48.03 \\
 & 3DZip~\cite{baek2026threedzip} & 42.06 & 29.95 & 48.56 \\
 & \method & \textbf{\PPVSI} & \textbf{\PPScanQA} & \textbf{\PPSQAThreeD} \\
\midrule
1024 & CoVeR~\cite{bui2026cover} & 44.98 & 30.78 & 48.76 \\
 & 3DZip~\cite{baek2026threedzip} & 41.96 & 30.59 & 48.74 \\
 & \method & \textbf{\PPHighVSI} & \textbf{\PPHighScanQA} & \textbf{\PPHighSQAThreeD} \\
\bottomrule
\end{tabular*}
\end{table}

The extended VSI-Bench sweep covers nominal caps of 242, 256, 484, 512, 726, 968, 1,024, 1,210, 1,452, 1,694, 1,936, 2,178 and, where supported, 2,420 tokens. The main-paper plot focuses on realized lengths up to 1,936 tokens, corresponding to at least 20\% token reduction. Its horizontal coordinate is the mean realized visual-token count across all 5,130 questions, excluding text and separators; the upper axis reports reduction $1-\bar{N}/2{,}420$. Scores retain the official eight-task aggregation. Lines connect discrete evaluated configurations. The 100\% reduction mark denotes the zero-token axis boundary; the smallest evaluated cap is 242.

3DZip realizes on average 241.25, 332.30 and 339.58 tokens at the three caps in Table~\ref{tab:gr20budget}, respectively. Higher caps can produce the same saturated compressed sequence; coincident points are drawn once. Its curve is not extrapolated to unsupported lengths. The HiSC-input port likewise has no 2,420-token point. For selection-only methods that recover the identical full input, the full-input endpoint reuses the verified common-checkpoint result. PlanePruner's default remains 512 tokens: the slightly higher score at 484 tokens (47.09 versus 47.02) is part of the inference sweep, not a new model-selection decision.
Table~\ref{tab:fullvsisweep} records the complete current-model sweep. For the QA comparison in Table~\ref{tab:gr20budget}, 3DZip's realized lengths are 256, 399--512 and 399--1,024 tokens, with question-weighted means of 256, 507.20 and 897.10. These QA counts differ from VSI because the evaluated inputs differ. Both comparisons retain complete evaluation sets without padding or exact-length filtering.

\begin{table*}[t]
\centering\small\setlength{\tabcolsep}{3pt}
\caption{\textbf{Complete VSI-Bench inference-budget sweep.} Official eight-task average scores for the same checkpoints as main-paper Figure~\ref{fig:vsibudget}. PlanePruner uses $\alpha=0.75$. All methods except 3DZip realize the cap; its mean output length is listed separately. At 2,420 tokens, PlanePruner bypasses compression but retains its learned residual and adapters; the other reported endpoints recover Full. Dashes denote unavailable settings; bold marks the highest score per cap. Equivalent outputs are reused.}
\label{tab:fullvsisweep}
\begin{tabular*}{\textwidth}{@{\extracolsep{\fill}}rllllllllr@{}}\toprule
Cap & PlanePruner & CoVeR & 3DZip & HiSC-input & SeGPruner & VisPruner & VisionZip & V-CAST & \shortstack{3DZip\\tokens}\\\midrule
242 & \textbf{45.52} & 42.04 & 41.70 & 40.72 & 37.13 & 37.50 & 36.25 & 35.10 & 230.61 \\
256 & \textbf{45.77} & 42.43 & 41.77 & 41.47 & 36.78 & 37.50 & 37.02 & 35.29 & 241.25 \\
484 & \textbf{47.09} & 44.30 & 42.16 & 42.41 & 39.64 & 39.43 & 39.37 & 38.88 & 329.37 \\
512 & \textbf{47.02} & 43.62 & 42.06 & 42.53 & 40.09 & 39.54 & 39.51 & 38.86 & 332.30 \\
726 & \textbf{46.66} & 44.56 & 41.96 & 43.44 & 40.80 & 40.66 & 41.11 & 40.55 & 338.95 \\
968 & \textbf{46.77} & 44.99 & 41.96 & 42.78 & 41.89 & 42.29 & 42.26 & 41.74 & 339.58 \\
1024 & \textbf{46.34} & 44.98 & 41.96 & 42.89 & 42.14 & 42.15 & 42.59 & 41.49 & 339.58 \\
1210 & \textbf{46.04} & 44.25 & 41.96 & 42.61 & 42.92 & 42.49 & 42.45 & 42.22 & 339.58 \\
1452 & \textbf{46.25} & 45.04 & 41.96 & 43.41 & 42.99 & 42.85 & 42.84 & 42.30 & 339.58 \\
1694 & \textbf{46.17} & 44.42 & 41.96 & 43.37 & 43.08 & 42.53 & 42.99 & 43.03 & 339.58 \\
1936 & \textbf{46.14} & 44.31 & 41.96 & 43.75 & 43.38 & 42.68 & 43.31 & 43.04 & 339.58 \\
2178 & \textbf{46.18} & 43.61 & 41.96 & 43.25 & 43.13 & 43.15 & 43.48 & 42.71 & 339.58 \\
2420 & \textbf{45.78} & 43.20 & -- & -- & 43.20 & 43.20 & 43.20 & 43.20 & -- \\
\bottomrule\end{tabular*}\end{table*}

\subsection{Forty-view inference and plane-input robustness}
\label{sec:suppextensions}
Table~\ref{tab:defaultforty} evaluates the same trained checkpoints on 40 views at two caps. The original 20-view sequence is a subset of the 40 selected views from the same video. QA uses aligned measured depth and cameras, with normalization and descriptors reconstructed for the expanded views. VSI uses a shared 40-view LingBot-Map configuration for generic geometry, with fitted planes additionally used by PlanePruner. Thus the VSI comparison changes both observations and geometry generation, and is not a controlled attribution to frame count alone. More sampled views do not imply a longer source video.
\begin{table}[!htbp]\centering\small
\caption{\textbf{Forty-view inference.} Fixed 20-view-trained checkpoints; PlanePruner uses $\alpha=0.75$, baselines use the common frozen Full-trained checkpoint. QA uses measured geometry; VSI uses a shared recomputed 40-view Map geometry configuration. Bold marks the best within each token cap.}\label{tab:defaultforty}
\setlength{\tabcolsep}{3pt}
\begin{tabular*}{\linewidth}{@{\extracolsep{\fill}}rlrrr@{}}\toprule
Cap & Method & VSI$\uparrow$ & ScanQA$\uparrow$ & SQA3D$\uparrow$\\\midrule
512 & CoVeR & 43.75 & 28.79 & 47.85\\
512 & 3DZip & 43.91 & \textbf{29.41} & 48.31\\
512 & PlanePruner & \textbf{47.22} & 29.07 & \textbf{49.05}\\
\midrule
1024 & CoVeR & 45.24 & 30.52 & 49.13\\
1024 & 3DZip & 43.90 & \textbf{30.97} & 48.96\\
1024 & PlanePruner & \textbf{48.35} & 30.82 & \textbf{49.59}\\
\bottomrule\end{tabular*}\end{table}

PlanePruner remains ahead of the frozen baseline references on VSI in both 40-view settings; the larger cap benefits VSI in this input configuration. At 512 tokens, ScanQA decreases relative to the default 20-view setting, while SQA3D and VSI increase slightly. The effect of additional views therefore depends on both the task and the token budget. All rows retain their original trained weights and are separate from matched-adaptation baselines.

We evaluate robustness by removing plane inputs from half or all views at inference (Table~\ref{tab:missingplanes}), keeping model weights, appearance, generic geometry, representative positions and the 512-token budget fixed. Pooling weights are rebuilt for all four visual streams. A fixed scene/frame hash selects ten of the twenty views for 50\% masking.
\begin{table}[!htbp]\centering\small
\caption{\textbf{Missing plane inputs at inference.} Both conditions remove plane memberships without retraining. (a) No fitted-plane support retains the valid-but-unpartitioned fraction. (b) Strict removal clears all 16 plane channels.}\label{tab:missingplanes}
\setlength{\tabcolsep}{2pt}
\begin{tabular*}{\linewidth}{@{\extracolsep{\fill}}lrrr@{}}
\multicolumn{4}{@{}l}{\textbf{(a) No fitted-plane support: three benchmarks}}\\[2pt]
\toprule
Masked views & VSI$\uparrow$ & ScanQA$\uparrow$ & SQA3D$\uparrow$\\\midrule
0\% (default) & \PPVSI & \PPScanQA & \PPSQAThreeD\\
50\% & 46.81 & 29.88 & 48.91\\
100\% & 46.69 & 30.12 & 48.71\\
\bottomrule\end{tabular*}
\par\medskip
\begin{tabular*}{\linewidth}{@{\extracolsep{\fill}}lrrr@{}}
\multicolumn{4}{@{}l}{\textbf{(b) All plane channels zero: three benchmarks}}\\[2pt]
\toprule
Masked views & VSI$\uparrow$ & ScanQA$\uparrow$ & SQA3D$\uparrow$\\\midrule
0\% (default) & \PPVSI & \PPScanQA & \PPSQAThreeD\\
50\% & 46.55 & 30.05 & 49.08\\
100\% & 46.82 & 30.01 & 48.91\\
\bottomrule\end{tabular*}\end{table}

After plane-guided adaptation, PlanePruner remains robust to partial or complete removal of plane inputs at inference, with trained weights, appearance and generic geometry retained. VSI-Bench drops by less than 0.5 points across the tested masks, and QA changes remain small under both masking conditions. The separately trained residual-input controls in main-paper Table~\ref{tab:ablations} show the benefit of aligned plane information during adaptation; the masking tests assess the resulting model's robustness to missing plane inputs at inference.

\subsection{Default-scale task scores and prediction diagnostics}
\label{sec:suppnumeric}
VSI's numerical tasks use mean relative accuracy over the official tolerance thresholds, while multiple-choice tasks use accuracy. The overall score equally weights eight tasks; relative direction first averages its easy, medium and hard bins. Task populations are: 565 counting, 834 absolute-distance, 953 object-size, 288 room-size, 710 relative-distance, 968 direction (217/378/373 by difficulty), 194 route-planning and 618 appearance-order questions. The comparison uses original official item scores and parsing, without changing units or rescoring selected outputs.

\begin{table*}[!htbp]\centering\small
\caption{\textbf{Numerical-answer diagnostics from existing predictions.} Official task scores on all questions: 288 Room Size, 953 Object Size and 565 Counting. Room parse counts finite numerical responses; parsing failures receive zero official credit. The seven-task mean excludes Room Size and is diagnostic only. Relative error is $|\hat y-y|/y$ for prediction $\hat y$ and reference $y$; error comparisons in the text use pair-specific jointly parsed questions.}\label{tab:numericdiagnostics}
\setlength{\tabcolsep}{3pt}
\begin{tabular*}{\linewidth}{@{\extracolsep{\fill}}lrrrrr@{}}\toprule
Model & Room parse & Room Size$\uparrow$ & Object Size$\uparrow$ & Counting$\uparrow$ & Seven-task mean$\uparrow$\\\midrule
Generic geometry & 51/288 & 3.26 & 57.30 & 55.82 & 45.43\\
Shuffled planes & 170/288 & 21.18 & 57.26 & 57.20 & 46.04\\
CoVeR (frozen) & 190/288 & 30.00 & 59.03 & 58.25 & 45.57\\
CoVeR (adapted) & 252/288 & 37.47 & 59.53 & 55.50 & 46.61\\
3DZip (frozen) & 227/288 & 32.47 & 57.89 & 53.91 & 43.43\\
3DZip (adapted) & 288/288 & 35.24 & 61.97 & 56.83 & 40.82\\
\midrule
PlanePruner & 276/288 & \textbf{41.74} & \textbf{64.09} & \textbf{60.37} & \textbf{47.77}\\
\bottomrule\end{tabular*}\end{table*}

We analyze the existing predictions with the unchanged official parser and scorer. Table~\ref{tab:numericdiagnostics} shows that the gains extend beyond Room Size: PlanePruner also leads the diagnostic mean of the other seven tasks against both frozen and matched-adapted baselines. This diagnostic retains each task's official score and does not replace the official eight-task Avg. All seven models return valid numeric answers for all 953 Object Size questions. On pair-specific common parsed subsets, PlanePruner has lower mean absolute relative error for Object Size and Counting than each listed comparator, supporting an estimation benefit beyond numerical-response coverage.

Compared with the generic-geometry and shuffled-plane controls, PlanePruner improves both numerical-response coverage and the official Room Size score. On the jointly parsed questions, mean relative error falls from 73.84\% to 42.81\% against Generic geometry ($n=51$), and from 72.04\% to 47.53\% against Shuffled planes ($n=167$). These paired comparisons further support the contribution of aligned plane information. Against external baselines, mean relative error on jointly parsed answers varies by comparator despite the higher official Room Size scores, reflecting the different weighting of large errors by the threshold-based score and unbounded mean error.

Table~\ref{tab:defaultvsici} reports paired-video intervals computed from the existing predictions using 10,000 resamples and the official aggregation. These post-hoc intervals quantify evaluation-set uncertainty for the reported trained models at $\alpha=0.75$. Unit-scale intervals are reported separately in Sec.~\ref{sec:suppreplication}.
\begin{table}[!htbp]\centering\small
\caption{\textbf{Default PlanePruner minus each comparator on VSI.} Paired-video percentile intervals from the default-scale predictions, conditional on the retained trained models. Differences use unrounded scores.}\label{tab:defaultvsici}
\setlength{\tabcolsep}{3pt}
\begin{tabular*}{\linewidth}{@{\extracolsep{\fill}}lrr@{}}\toprule
Comparator & Difference$\uparrow$ & 95\% interval\\\midrule
Generic geometry & +6.86 & $[5.56, 8.12]$\\
Shuffled planes & +4.08 & $[2.84, 5.29]$\\
CoVeR (frozen) & +3.39 & $[2.07, 4.72]$\\
3DZip (frozen) & +4.96 & $[3.49, 6.43]$\\
CoVeR (adapted) & +1.55 & $[0.25, 2.83]$\\
3DZip (adapted) & +6.90 & $[5.56, 8.23]$\\
\bottomrule\end{tabular*}\end{table}
\subsection{Repeated training and residual strength}
\label{sec:suppreplication}
The unit-scale residual study uses three paired training seeds, 20261023--20261025, with shared data order, language-adapter initialization and development-selection protocol within each seed. The complete model selects updates 5,644, 8,466 and 8,466, respectively. Table~\ref{tab:gr20complete} summarizes the five residual-input variants. All residual encoders have the same 530,048-parameter architecture; inactive descriptor channels are zero. The no-residual control has no encoder. These are unit-scale results, separate from the default-scale main-paper ablations.

\begin{table}[!htbp]\centering\footnotesize
\caption{Unit-scale residual results ($\alpha=1$): mean $\pm$ sample standard deviation over three training seeds.}\label{tab:gr20complete}
\setlength{\tabcolsep}{2pt}
\begin{tabular*}{\linewidth}{@{\extracolsep{\fill}}lrrr@{}}\toprule
Variant & VSI-Bench $\uparrow$ & ScanQA $\uparrow$ & SQA3D $\uparrow$ \\\midrule
No residual & 39.50 $\pm$ 3.54 & 30.23 $\pm$ 0.33 & 48.07 $\pm$ 1.21 \\
\shortstack[l]{Appearance\\only} & 42.41 $\pm$ 2.52 & 29.73 $\pm$ 0.44 & 47.22 $\pm$ 0.42 \\
\shortstack[l]{Generic\\geometry} & 39.04 $\pm$ 2.18 & 29.73 $\pm$ 0.59 & 48.18 $\pm$ 0.94 \\
\shortstack[l]{PlanePruner\\($\alpha=1$)} & 46.47 $\pm$ 1.29 & 29.66 $\pm$ 0.27 & 48.80 $\pm$ 0.79 \\
Shuffled planes & 41.36 $\pm$ 2.32 & 29.80 $\pm$ 0.10 & 47.53 $\pm$ 0.59 \\
\bottomrule\end{tabular*}\end{table}

\begin{table}[!htbp]\centering\small
\caption{Paired VSI differences: \unitmethod{} minus each named control, in points. Video-cluster intervals use 10,000 common resamples of the 288 videos (seed 20261113), averaging the three frozen seed-pair differences. They condition on these training seeds, and are exploratory without multiplicity adjustment.}\label{tab:gr20pairedvideos}
\setlength{\tabcolsep}{2pt}
\begin{tabular*}{\linewidth}{@{\extracolsep{\fill}}lrrr@{}}\toprule
Seed / statistic & \shortstack{vs. Appearance\\only} & \shortstack{vs. Generic\\geometry} & \shortstack{vs. Shuffled\\planes} \\\midrule
23 & +5.86 & +6.15 & +3.87 \\
24 & +6.59 & +7.63 & +8.91 \\
25 & -0.26 & +8.50 & +2.54 \\
Mean & +4.06 & +7.43 & +5.11 \\
95\% interval & [3.32,4.81] & [6.61,8.24] & [4.32,5.91] \\
\bottomrule\end{tabular*}\end{table}

\paragraph{QA transfer across token budgets.}
Table~\ref{tab:gr20cdqabudget} retains the cross-budget QA comparison of the generic-geometry and plane-conditioned encoders. These are the same three paired, 512-token-trained checkpoints at unit scale, with no budget-specific retraining. Every setting covers all 4,675 ScanQA and 3,519 SQA3D questions under measured geometry, the original prompt and the same strict-EM scorer.

\begin{table}[!htbp]\centering\footnotesize
\caption{Unit-scale ($\alpha=1$) QA budget transfer of the original generic-geometry and Plane residual checkpoints. Strict EM (\%), mean $\pm$ sample standard deviation over three paired seeds. All checkpoints were trained at 512 tokens and selected by the original development rule; no budget-specific retraining.}\label{tab:gr20cdqabudget}
\setlength{\tabcolsep}{3pt}
\begin{tabular*}{\linewidth}{@{\extracolsep{\fill}}llrr@{}}\toprule
Variant & Tokens & ScanQA & SQA3D \\ \midrule
Generic geometry & 256 & $27.89 \pm 0.36$ & $47.33 \pm 1.30$ \\
Plane residual & 256 & $28.47 \pm 0.23$ & $47.43 \pm 0.56$ \\
Generic geometry & 512 & $29.73 \pm 0.59$ & $48.18 \pm 0.94$ \\
Plane residual & 512 & $29.66 \pm 0.27$ & $48.80 \pm 0.79$ \\
Generic geometry & 1024 & $29.75 \pm 0.66$ & $49.10 \pm 0.91$ \\
Plane residual & 1024 & $30.56 \pm 0.30$ & $49.58 \pm 0.85$ \\
\bottomrule\end{tabular*}\end{table}

The plane encoder improves mean SQA3D EM at all three caps, but the third training run has a negative SQA3D difference at every cap. Mean ScanQA gains are also budget-dependent. Unlike the VSI trend, mean QA scores rise at the largest evaluated cap.

Plane descriptors improve VSI over generic geometry and shuffled planes in all three paired runs. The comparison with appearance-only encoding varies across runs, and mean ScanQA EM remains below the no-residual control. The gains are clearest on spatial reasoning transfer to VSI-Bench. Table~\ref{tab:gr20pairedvideos} gives paired-video intervals for the VSI differences.

\begin{table*}[!htbp]\centering\small
\caption{Residual-strength sensitivity on the 2,972-question development set (58 scenes), seed 20261023, checkpoint 5,644. EM is reported in percent and differences in percentage points. The $\alpha=1$ row reuses the unit-scale evaluation. Confidence intervals are paired scene-bootstrap intervals for the mean of the two budgets, unadjusted for the four candidates. Scale selection uses only development results.}\label{tab:residualcalibration}
\begin{tabular*}{\textwidth}{@{\extracolsep{\fill}}lrrrrl@{}}\toprule
Fixed coefficient & 512 EM & 1,024 EM & Mean EM & $\Delta$ mean & 95\% interval \\ \midrule
Unit scale $(1,1)$ & 20.05 & 19.78 & 19.92 & --- & --- \\
Global $\alpha=0.50$ & 20.09 & 19.72 & 19.90 & -0.02 & [-0.28, +0.25] \\
Global $\alpha=0.75$ & 20.32 & 19.62 & 19.97 & +0.05 & [-0.20, +0.30] \\
Retained/pooled $(0,1)$ & 19.82 & 19.85 & 19.84 & -0.08 & [-0.31, +0.14] \\
Retained/pooled $(0.50,1)$ & 20.02 & 19.65 & 19.84 & -0.08 & [-0.37, +0.21] \\
\bottomrule\end{tabular*}\end{table*}

\begin{table*}[!tbp]\centering\small
\caption{Complete results for three training runs at two fixed inference scales. Each run uses its development-selected checkpoint across datasets and scales. The main-paper model uses seed 20261023 at $\alpha=0.75$. Mean $\pm$ sample SD summarizes variation across the three runs.}\label{tab:fixed075threeseedvsi}
\setlength{\tabcolsep}{5pt}
\begin{tabular*}{\linewidth}{@{\extracolsep{\fill}}lrrrrr@{}}\toprule
Training seed & Checkpoint & $\alpha$ & VSI-Bench $\uparrow$ & ScanQA $\uparrow$ & SQA3D $\uparrow$ \\\midrule
20261023 & 5644 & 1 & \PPUnitVSI & \PPUnitScanQA & \PPUnitSQAThreeD \\
20261023 (main) & 5644 & 0.75 & \PPVSI & \PPScanQA & \PPSQAThreeD \\
20261024 & 8466 & 1 & 47.60 & 29.71 & 49.64 \\
20261024 & 8466 & 0.75 & 47.31 & 29.73 & 49.45 \\
20261025 & 8466 & 1 & 45.06 & 29.37 & 48.08 \\
20261025 & 8466 & 0.75 & 44.81 & 29.33 & 48.34 \\
\midrule
Mean $\pm$ sample SD & -- & 1 & 46.47 $\pm$ 1.29 & 29.66 $\pm$ 0.27 & 48.80 $\pm$ 0.79 \\
Mean $\pm$ sample SD & -- & 0.75 & 46.38 $\pm$ 1.37 & 29.72 $\pm$ 0.39 & 48.92 $\pm$ 0.56 \\
\bottomrule\end{tabular*}\end{table*}

\subsection{Sensitivity to residual strength}
\label{sec:scaling}
The encoder and adapters are trained with unit gain. Inference scaling changes neither weights, representatives, token count nor DeepStack features. On the original 2,972-question ScanQA development split, we compare global scales $\alpha\in\{0.5,0.75,1\}$ and separate retained/pooled scales $(0,1)$ and $(0.5,1)$ for the original checkpoint. The selection rule requires higher mean development EM over 512 and 1,024 tokens without decreasing 512-token EM. Global $\alpha=0.75$ is the only candidate meeting both criteria and is shared across datasets.

The selected scale gains eight correct answers at 512 tokens and loses five at 1,024. Its mean development change is $+0.05$ points, with a paired-scene interval spanning zero (Table~\ref{tab:residualcalibration}). The scale is selected using development results and fixed for final QA and VSI evaluation.

\paragraph{Reported training run.}
The main-paper model uses seed 20261023 and its development-selected checkpoint 5,644 across all three datasets. Table~\ref{tab:fixed075threeseedvsi} reports all three runs, each with a shared checkpoint across datasets.

For the reported run, scaling adds nine correct ScanQA and ten SQA3D answers; its VSI change is $+0.26$ points with paired-video interval $[-0.28,0.80]$. The other two runs have negative VSI changes, giving a three-run mean change of $-0.09$ points with interval $[-0.39,0.21]$. Videos are resampled jointly across runs, yielding intervals conditional on these trained models. The scale and checkpoints remain fixed throughout.

\subsection{Aggregation without residual adaptation}
Appearance-only pooling selects and aggregates using visual similarity. Image-space pooling uses image-coordinate anchors and appearance/proximity weights, without plane affinity. Table~\ref{tab:frozenpooling} evaluates these two reference rules on the same frozen Full-trained checkpoint. Neither has a learned residual; they complement the trained residual-input controls of main-paper Table~\ref{tab:ablations}.

\begin{table}[!tbp]\centering\small
\caption{\textbf{Frozen pooling references.} Same Full-trained checkpoint, 20 views and exactly 512 tokens; no learned residual or compression-specific adaptation. These internal pooling controls differ from the trained residual-input ablations.}\label{tab:frozenpooling}
\setlength{\tabcolsep}{2pt}
\begin{tabular*}{\linewidth}{@{\extracolsep{\fill}}lrrr@{}}\toprule
Pooling & VSI-Bench $\uparrow$ & ScanQA $\uparrow$ & SQA3D $\uparrow$ \\\midrule
Appearance-only & 42.74 & 28.66 & 47.43 \\
Image-space & 42.37 & 28.83 & 47.80 \\
\bottomrule\end{tabular*}\end{table}

\section{Qualitative evidence and selection protocols}
\label{sec:suppqualitative}
\begin{figure*}[!t]
\centering
\includegraphics[width=\linewidth]{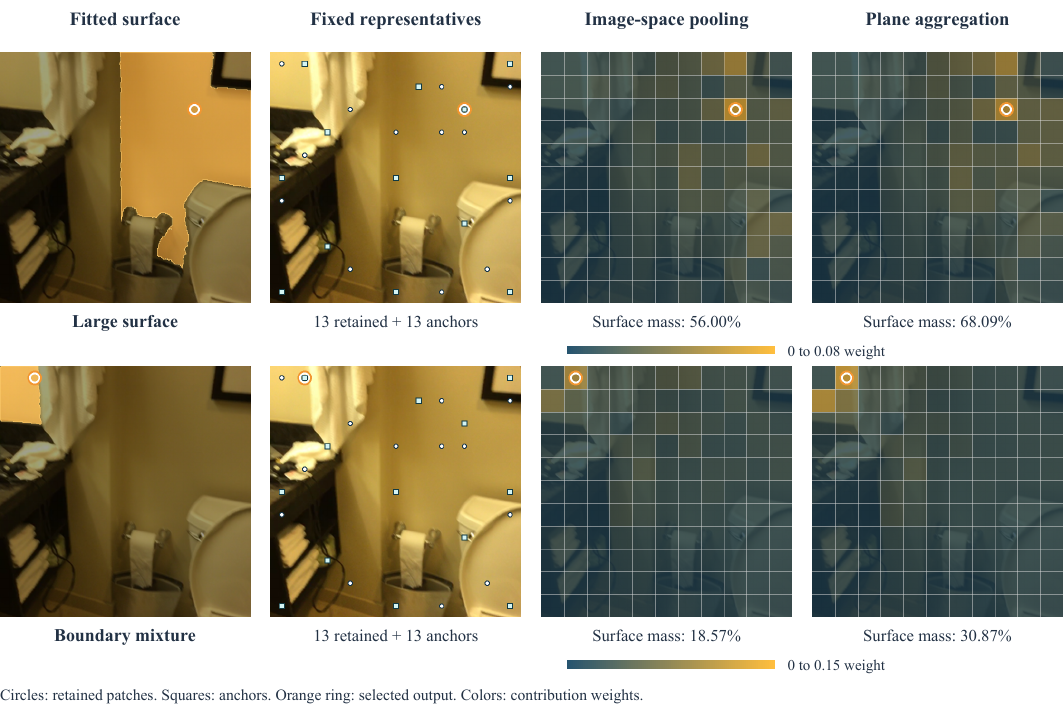}
\caption{\textbf{Actual token support on a common frame.} ScanNet scene 0260, raw frame 308; Raw geometry, 20 views and 512 scene tokens. This frame has 26 outputs, unchanged between Image-space and Plane. Circles denote 13 retained patches, squares 13 aggregation anchors, and the orange ring the selected output. Each heatmap is one normalized pooling row; warmer colors indicate greater source contribution, with a common linear scale within a row. Surface mass is the pooling-weighted membership in the highlighted fitted plane. The upper row uses the largest plane by patch support; the lower row uses a mixed boundary anchor. Both are computed from archived frozen features independently of QA outcomes. Residual encoding keeps the Plane map unchanged.}
\label{fig:supportsfull}
\end{figure*}
\subsection{Plane-affinity illustration in the main paper}
Main-paper Figure~\ref{fig:plane_motivation} uses archived ScanNet views scene0157\_00/frame 232 and scene0386\_00/frame 104. Each illustrated frame has 26 outputs. Frozen features, representative locations, appearance/proximity terms and token budgets are identical between conditions; only the plane-affinity term changes. Colors identify the two marked output tokens, not plane identities. Display masks use the dominant source-to-anchor assignment, while actual feature pooling remains soft. Other output groups are uncolored rather than removed.

We selected these views to illustrate aggregation across adjacent panels and a countertop/cabinet boundary. With representative positions and appearance/proximity terms fixed, the comparison isolates the effect of plane affinity on source-to-anchor assignments.

\subsection{Default-model VSI qualitative examples}
The four-task qualitative figure in the main paper uses the default PlanePruner at $\alpha=0.75$ and the same compression-adapted CoVeR throughout. Both receive the same 20 sampled views and a 512-token cap. For numerical examples, selection requires finite numeric outputs from both models, an exact reference match and full official item credit for PlanePruner, and a different CoVeR estimate with less than full credit. We inspect the first four eligible question IDs per numerical task for visible scene context. The displayed whiteboard-size and sofa-counting examples have official per-item mean relative accuracy (MRA, higher is better) of 1.00 versus 0.30 and 1.00 versus 0.10, respectively.

The two relational examples are selected from scenes with full official credit for PlanePruner and a different CoVeR choice, favoring visible object context and complete, readable questions. Reference and prediction letters retain the original option mapping. The office is reused for a distinct directional question; the distance example shows the television and its neighboring table. All displayed photographs are actual sampled inputs, with only preprocessing padding removed. Evaluation uses the full input sequence. The original questions, outputs and item scores are preserved. These selected successes illustrate numerical and relational reasoning; aggregate performance is reported over the complete benchmarks.

\subsection{Fixed-aggregation supports at a shared anchor}
Figure~\ref{fig:supportsfull} compares aggregation weights with identical frozen features, representatives and budget on scene0260\_00, frame 308. The cases use the largest fitted plane by patch support and a mixed boundary anchor, selected from geometry and pooling weights without QA outcomes. Pooling-weighted membership in the highlighted plane changes from 56.00\% to 68.09\% for the large surface and from 18.57\% to 30.87\% for the boundary mixture. Both aggregation rules use the same deterministic representatives, and residual encoding preserves their locations and aggregation weights. Plane guidance thus changes the sources contributing to each output while preserving token allocation.

\section{Efficiency and scene reuse}
\label{sec:suppefficiency}
This section expands main-paper Table~\ref{tab:efficiencymain} with first-use latency, reusable preparation stages and aggregate device memory. Cached-query timing and processing a previously unseen scene are measured separately.
\begin{table*}[!htbp]\centering\small
\caption{\textbf{First-use and cached inference under a common eight-H20 allocation.} Times are medians of nine valid runs (three scenes, three repetitions). Time to first token (TTFT), First answer and First 8Q start from sampled RGB frame files and include scene preparation. Cached 8Q excludes preparation; Query averages the incremental wall times of questions 2--8 within each run. All answers use fresh language key--value caches and natural-stop greedy decoding with a 16-token maximum.}\label{tab:defaultreuse}
\setlength{\tabcolsep}{3pt}
\begin{tabular*}{\linewidth}{@{\extracolsep{\fill}}lrrrrrr@{}}\toprule
Method & Prep. (s) & TTFT (s) & First answer (s) & First 8Q (s) & Cached 8Q (s) & Query (ms)\\\midrule
Full & 0.60 & 1.01 & 1.07 & 4.72 & 4.11 & 523.2\\\midrule
CoVeR & 4.23 & 4.37 & 4.44 & 5.99 & 1.81 & 233.1\\
3DZip & 4.43 & 4.57 & 4.70 & 6.29 & 1.84 & 240.7\\
\method & 14.58 & 14.73 & 14.91 & 16.53 & 2.07 & 270.2\\
\bottomrule\end{tabular*}\end{table*}
\begin{table*}[!htbp]\centering\small
\caption{\textbf{Preparation stages and aggregate memory.} Stage times (s) are medians over the same nine runs. Planes includes plane extraction and enabled boundary refinement; Comp. includes descriptor reading, residual encoding when applicable, and aggregation-map construction. Peak total is the maximum simultaneous device-memory sum across the allocation, including preparation. Stage medians are not summed to obtain the directly measured wall times in Table~\ref{tab:defaultreuse}.}\label{tab:reuseprep}
\setlength{\tabcolsep}{3pt}
\begin{tabular*}{\linewidth}{@{\extracolsep{\fill}}lrrrrrr@{}}\toprule
Method & Map (s) & Planes (s) & Descriptors (s) & Vision (s) & Comp. (s) & Peak total (GiB)\\\midrule
Full & -- & -- & -- & 0.14 & -- & 22.73\\\midrule
CoVeR & 3.10 & -- & 0.25 & 0.14 & 0.05 & 31.38\\
3DZip & 3.09 & -- & 0.26 & 0.14 & 0.18 & 31.46\\
\method & 3.10 & 9.37 & 1.04 & 0.14 & 0.16 & 65.08\\
\bottomrule\end{tabular*}\end{table*}
\paragraph{Timing scope and reuse model.}

First-use timing starts from the sampled RGB frame files and includes image loading and preprocessing, predicted geometry, alignment, plane extraction and boundary refinement where applicable, visual encoding, descriptors, residual encoding, aggregation, language prefill and generation. Timing begins after model loading and warm-up, with the filesystem cache retained; video-frame extraction is excluded. Let $M$ be the number of questions, $q_m$ the $m$-th question, $T_{\rm scene}$ the shared preparation time, and $T_{\rm query}(q_m)$ the remaining execution time for that question. The amortized time per question is
\begin{equation}
\overline T(M)=\frac{T_{\rm scene}}{M}+\frac{1}{M}\sum_{m=1}^{M}T_{\rm query}(q_m).
\label{eq:reusecost}
\end{equation}
Scene preparation is incurred once and can be completed offline before answering questions; its cost is shared across queries.

\subsection{Default-scale multi-question reuse}
\label{sec:suppreuse}
Tables~\ref{tab:defaultreuse} and~\ref{tab:reuseprep} compare the default $\alpha=0.75$ model with Full, frozen CoVeR and 3DZip on the same physical allocation of eight NVIDIA H20 GPUs and 96 CPU cores. Compression baselines retain their native rules on the common Full-trained checkpoint, rather than the matched-adaptation models. All methods use 20 frames. Full retains 2,420 tokens without geometry or compression; CoVeR and PlanePruner return 512 tokens, while native 3DZip output lengths range from 320 to 472 under the same cap. Map and language inference run on the primary device, while PlanePruner distributes frame-level plane extraction across the allocation. Methods are timed sequentially, without simultaneous competing jobs.

The scenes are ARKitScenes 41069025, ScanNet scene0025\_01 and ScanNet++ 09c1414f1b, each with eight fixed questions. Each method--scene pair receives one warm-up and three measured repetitions with fresh derived geometry and visual caches. Times are medians over the nine measured runs. Greedy decoding stops naturally at the end of each answer or at the 16-token limit, so generated answer lengths vary.

The timing implementation retains the frozen extractor and descriptor computations, but parallelizes frames and runs SAM on GPUs rather than on the CPU as in Table~\ref{tab:geom}. On the three timing scenes, the regenerated geometry, descriptors and answer tokens match the CPU reference. Benchmark accuracy uses the original geometry caches, while timing uses regenerated geometry.

Within a scene, PlanePruner caches the residual-enhanced source features $\widetilde X=X+\alpha\Delta X$, the three unchanged DeepStack streams, representatives, aggregation weights $W$ and image-grid metadata. PlanePruner computes the residual once during preparation; each compressed method applies its cached aggregation weights to the cached visual features for each question. All methods start fresh language-model key--value (KV) caches. Cached 8Q measures all eight answers after scene preparation. The Query column averages incremental wall times from completion of the first answer through completion of the eighth answer, then takes the median over runs. It therefore includes pooling, question preprocessing and dispatch in addition to language inference. PlanePruner's online query latency is 48.4\% below Full and approximately 29--37\,ms above the compressed baselines, while its plane-processing cost is shared across questions.

\subsection{Geometry preprocessing and first-use scope}
Fresh scene preparation takes 14.58\,s for PlanePruner, compared with 4.23--4.43\,s for the compressed baselines and 0.60\,s for Full. Table~\ref{tab:reuseprep} locates most of the additional cost in plane extraction and boundary refinement; Map and visual-encoding times remain similar among compressed methods. Table~\ref{tab:defaultreuse} includes this preparation cost in the first-use measurements and reports cached-query latency separately.

\paragraph{Memory scope.}
Device memory is sampled concurrently across the allocation every 20\,ms throughout preparation and answering. The main-paper table reports the largest per-device peak over all runs: 18.57, 27.23, 27.30 and 32.28\,GiB for Full, CoVeR, 3DZip and PlanePruner. Table~\ref{tab:reuseprep} reports the maximum simultaneous aggregate across devices. These values include resident geometry models and parallel preparation workers where applicable. PlanePruner's higher aggregate memory reflects its parallel scene preparation.

\subsection{Residual arithmetic and FLOPs scope}
The final model compresses 2,420 source patches to 512 visual outputs. Its residual applies a $44\to128\to4096$ mapping to each source patch before the fixed pooling matrix is applied. The two linear maps require $2{,}420(44\cdot128+128\cdot4096)$ multiply--accumulates, approximately 1.28 billion. Counting a multiply and an add separately gives approximately 2.56 GFLOPs per scene; the resulting features are cached for repeated questions. This is an analytical count for the two residual linear layers, excluding nonlinearities, normalization, descriptor construction, geometry, pooling and backbone inference. The pooling matrix is applied to the main and three auxiliary visual streams, with the residual present only in the main stream. Text and separator positions are additional to the visual budget.

\FloatBarrier

{\small\begin{thebibliography}{41}
\providecommand{\natexlab}[1]{#1}
\providecommand{\url}[1]{\texttt{#1}}
\expandafter\ifx\csname urlstyle\endcsname\relax
  \providecommand{\doi}[1]{doi: #1}\else
  \providecommand{\doi}{doi: \begingroup \urlstyle{rm}\Url}\fi

\bibitem[Alvar et~al.(2025)Alvar, Singh, Akbari, and Zhang]{alvar2025divprune}
Saeed~Ranjbar Alvar, Gursimran Singh, Mohammad Akbari, and Yong Zhang.
\newblock {DivPrune}: Diversity-based visual token pruning for large multimodal
  models.
\newblock In \emph{Proceedings of the IEEE/CVF Conference on Computer Vision
  and Pattern Recognition}, pages 9392--9401, 2025.

\bibitem[Azuma et~al.(2022)Azuma, Miyanishi, Kurita, and
  Kawanabe]{azuma2022scanqa}
Daichi Azuma, Taiki Miyanishi, Shuhei Kurita, and Motoaki Kawanabe.
\newblock {ScanQA}: {3D} question answering for spatial scene understanding.
\newblock In \emph{Proceedings of the IEEE/CVF Conference on Computer Vision
  and Pattern Recognition}, pages 19129--19139, 2022.

\bibitem[Baek and Kong(2026)]{baek2026threedzip}
Changwoo Baek and Kyeongbo Kong.
\newblock {3DZip}: Spatial-aware feature diversity-guided token compression for
  {3D} question answering.
\newblock In \emph{European Conference on Computer Vision}, pages 453--471.
  Springer, 2026.

\bibitem[Bolya et~al.(2023)Bolya, Fu, Dai, Zhang, Feichtenhofer, and
  Hoffman]{bolya2023tome}
Daniel Bolya, Cheng-Yang Fu, Xiaoliang Dai, Peizhao Zhang, Christoph
  Feichtenhofer, and Judy Hoffman.
\newblock {Token Merging: Your ViT But Faster}.
\newblock In \emph{International Conference on Learning Representations}, 2023.

\bibitem[Bui et~al.(2026)Bui, Elangovan, Anugu, Mohan, Ye, Wang, Huang, Ranjan,
  Chharia, and De~la Torre]{bui2026cover}
Nhat-Tan Bui, Varshini Elangovan, Arun~Reddy Anugu, Sreyas Mohan, Wei Ye, Dilin
  Wang, JQ Huang, Rakesh Ranjan, Aviral Chharia, and Fernando De~la Torre.
\newblock {CoVeR: Coverage-Based Token Pruning for Multi-View 3D Reasoning in
  VLMs}.
\newblock \emph{arXiv preprint arXiv:2609.08345}, 2026.

\bibitem[Chen et~al.(2024)Chen, Zhao, Liu, Bai, Lin, Zhou, and
  Chang]{chen2024fastv}
Liang Chen, Haozhe Zhao, Tianyu Liu, Shuai Bai, Junyang Lin, Chang Zhou, and
  Baobao Chang.
\newblock An image is worth 1/2 tokens after layer 2: Plug-and-play inference
  acceleration for large vision-language models.
\newblock In \emph{European Conference on Computer Vision}, pages 19--35, 2024.

\bibitem[Chen et~al.(2026)Chen, Gao, Zhang, Chen, Xue, Wang, Rupprecht, Cao,
  Zhu, Shen, Yao, and Xu]{chen2026lingbotmap}
Lin-Zhuo Chen, Jian Gao, Shangzhan Zhang, Yihang Chen, Nan Xue, Jianyuan Wang,
  Christian Rupprecht, Xun Cao, Xing Zhu, Yujun Shen, Yao Yao, and Yinghao Xu.
\newblock Geometric context transformer for streaming {3D} reconstruction.
\newblock In \emph{European Conference on Computer Vision}, pages 293--314.
  Springer, 2026.

\bibitem[Cheng et~al.(2024)Cheng, Yin, Fu, Guo, Yang, Kautz, Wang, and
  Liu]{cheng2024spatialrgpt}
An-Chieh Cheng, Hongxu Yin, Yang Fu, Qiushan Guo, Ruihan Yang, Jan Kautz,
  Xiaolong Wang, and Sifei Liu.
\newblock {SpatialRGPT}: Grounded spatial reasoning in vision-language models.
\newblock In \emph{Advances in Neural Information Processing Systems}, pages
  135062--135093, 2024.

\bibitem[Dai et~al.(2017)Dai, Chang, Savva, Halber, Funkhouser, and
  Nie{\ss}ner]{dai2017scannet}
Angela Dai, Angel~X. Chang, Manolis Savva, Maciej Halber, Thomas~A. Funkhouser,
  and Matthias Nie{\ss}ner.
\newblock {ScanNet}: Richly-annotated {3D} reconstructions of indoor scenes.
\newblock In \emph{Proceedings of the IEEE Conference on Computer Vision and
  Pattern Recognition}, pages 2432--2443, 2017.

\bibitem[Deng et~al.(2025)Deng, He, Jiang, Wang, Dayoub, and
  Reid]{deng2025threedllava}
Jiajun Deng, Tianyu He, Li Jiang, Tianyu Wang, Feras Dayoub, and Ian Reid.
\newblock {3D-LLaVA}: Towards generalist {3D LMMs} with omni superpoint
  transformer.
\newblock In \emph{Proceedings of the IEEE/CVF Conference on Computer Vision
  and Pattern Recognition}, pages 3772--3782, 2025.

\bibitem[Hu et~al.(2022)Hu, Shen, Wallis, Allen-Zhu, Li, Wang, Wang, and
  Chen]{hu2021lora}
Edward~J. Hu, Yelong Shen, Phillip Wallis, Zeyuan Allen-Zhu, Yuanzhi Li, Shean
  Wang, Lu Wang, and Weizhu Chen.
\newblock {LoRA}: Low-rank adaptation of large language models.
\newblock In \emph{International Conference on Learning Representations}, 2022.

\bibitem[Hu et~al.(2026)Hu, Lin, Long, Ran, Jiang, Wang, Zhu, Xu, Wang, and
  Pang]{hu2026g2vlm}
Wenbo Hu, Jingli Lin, Yilin Long, Yunlong Ran, Lihan Jiang, Yifan Wang,
  Chenming Zhu, Runsen Xu, Tai Wang, and Jiangmiao Pang.
\newblock {G$^2$VLM}: Geometry grounded vision language model with unified {3D}
  reconstruction and spatial reasoning.
\newblock In \emph{Proceedings of the IEEE/CVF Conference on Computer Vision
  and Pattern Recognition}, pages 9535--9546, 2026.

\bibitem[Huang et~al.(2026)Huang, Jiang, Zheng, Hu, Han, and
  Chen]{huang2026ppe}
Mouxiao Huang, Borui Jiang, Dehua Zheng, Hailin Hu, Kai Han, and Xinghao Chen.
\newblock {PPE: Positional Preservation Embedding for Token Compression in
  Multimodal Large Language Models}.
\newblock In \emph{International Conference on Learning Representations}, 2026.

\bibitem[Huang et~al.(2025)Huang, Zhou, and Han]{huang2025prunevid}
Xiaohu Huang, Hao Zhou, and Kai Han.
\newblock {PruneVid}: Visual token pruning for efficient video large language
  models.
\newblock In \emph{Findings of the Association for Computational Linguistics:
  ACL 2025}, pages 19959--19973, 2025.

\bibitem[Lei et~al.(2026)Lei, Wang, and Lee]{lei2026core}
Jingyu Lei, Gaoang Wang, and Der-Horng Lee.
\newblock {CORE}: Compact object-centric {REpresentations} as a new paradigm
  for token merging in {LVLMs}.
\newblock In \emph{Proceedings of the IEEE/CVF Conference on Computer Vision
  and Pattern Recognition}, pages 39593--39605, 2026.

\bibitem[Li et~al.(2026{\natexlab{a}})Li, Huang, Fu, Wang, and
  Liu]{li2026geo3dpruner}
Han Li, Zehao Huang, Jiahui Fu, Naiyan Wang, and Si Liu.
\newblock Geometry-guided {3D} visual token pruning for video-language models.
\newblock In \emph{Proceedings of the IEEE/CVF Conference on Computer Vision
  and Pattern Recognition}, pages 9615--9625, 2026{\natexlab{a}}.

\bibitem[Li et~al.(2025)Li, Yuan, Liu, Tang, Wang, Qin, Zhu, and
  Zhang]{li2024tokenpacker}
Wentong Li, Yuqian Yuan, Jian Liu, Dongqi Tang, Song Wang, Jie Qin, Jianke Zhu,
  and Lei Zhang.
\newblock {TokenPacker}: Efficient visual projector for multimodal {LLM}.
\newblock \emph{International Journal of Computer Vision}, 133\penalty0
  (10):\penalty0 6794--6812, 2025.

\bibitem[Li et~al.(2026{\natexlab{b}})Li, Zhao, Jiang, Yang, Su, and
  Zeng]{li2026segpruner}
Wenli Li, Kai Zhao, Haoran Jiang, Enquan Yang, Yi Su, and Dan Zeng.
\newblock {SeGPruner}: Semantic-geometric visual token pruner for {3D} question
  answering.
\newblock \emph{arXiv preprint arXiv:2603.29437}, 2026{\natexlab{b}}.

\bibitem[Lin et~al.(2026)Lin, Liu, Wang, Ma, and Ren]{lin2026vcast}
Xinying Lin, Xuyang Liu, Yiyu Wang, Teng Ma, and Wenqi Ren.
\newblock {V-CAST}: Video curvature-aware spatio-temporal pruning for efficient
  video large language models.
\newblock \emph{arXiv preprint arXiv:2603.27650}, 2026.

\bibitem[Ma et~al.(2026)Ma, Zhang, Wang, Song, Chen, and Zheng]{ma2026apet}
Qiankun Ma, Ziyao Zhang, Haofei Wang, Zhen Song, Jie Chen, and Hairong Zheng.
\newblock {ApET: Approximation-Error Guided Token Compression for Efficient
  VLMs}.
\newblock In \emph{Proceedings of the IEEE/CVF Conference on Computer Vision
  and Pattern Recognition}, pages 26306--26316, 2026.

\bibitem[Ma et~al.(2023)Ma, Yong, Zheng, Li, Liang, Zhu, and
  Huang]{ma2023sqa3d}
Xiaojian Ma, Silong Yong, Zilong Zheng, Qing Li, Yitao Liang, Song-Chun Zhu,
  and Siyuan Huang.
\newblock {SQA3D}: Situated question answering in {3D} scenes.
\newblock In \emph{International Conference on Learning Representations}, 2023.

\bibitem[Pan et~al.(2026)Pan, Yang, and Wang]{pan2026merge3d}
Tianbo Pan, Xingyi Yang, and Xinchao Wang.
\newblock {Merge3D}: Efficient {3D} multimodal {LLMs} via joint {2D-3D} token
  merging.
\newblock In \emph{Proceedings of the IEEE/CVF Conference on Computer Vision
  and Pattern Recognition}, pages 31066--31077, 2026.

\bibitem[Qu et~al.(2026)Qu, Liang, and Fu]{qu2026hisc}
Jiuhe Qu, Yingping Liang, and Ying Fu.
\newblock {HiSC: Hierarchical Spatial Clustering Token Compression for
  Efficient 3D Scene Understanding}.
\newblock \emph{arXiv preprint arXiv:2608.04610}, 2026.

\bibitem[{Qwen Team}(2025)]{bai2025qwen3vl}
{Qwen Team}.
\newblock {Qwen3-VL} technical report.
\newblock \emph{arXiv preprint arXiv:2511.21631}, 2025.

\bibitem[Rao et~al.(2021)Rao, Zhao, Liu, Lu, Zhou, and
  Hsieh]{rao2021dynamicvit}
Yongming Rao, Wenliang Zhao, Benlin Liu, Jiwen Lu, Jie Zhou, and Cho-Jui Hsieh.
\newblock {DynamicViT: Efficient Vision Transformers with Dynamic Token
  Sparsification}.
\newblock In \emph{Advances in Neural Information Processing Systems}, pages
  13937--13949, 2021.

\bibitem[Ravi et~al.(2025)Ravi, Gabeur, Hu, Hu, Ryali, Ma, Khedr, R{\"a}dle,
  Rolland, Gustafson, Mintun, Pan, Alwala, Carion, Wu, Girshick, Doll{\'a}r,
  and Feichtenhofer]{ravi2024sam2}
Nikhila Ravi, Valentin Gabeur, Yuan-Ting Hu, Ronghang Hu, Chaitanya Ryali,
  Tengyu Ma, Haitham Khedr, Roman R{\"a}dle, Chloe Rolland, Laura Gustafson,
  Eric Mintun, Junting Pan, Kalyan~Vasudev Alwala, Nicolas Carion, Chao-Yuan
  Wu, Ross Girshick, Piotr Doll{\'a}r, and Christoph Feichtenhofer.
\newblock {SAM 2}: Segment anything in images and videos.
\newblock In \emph{International Conference on Learning Representations}, pages
  28085--28128, 2025.

\bibitem[Ryoo et~al.(2021)Ryoo, Piergiovanni, Arnab, Dehghani, and
  Angelova]{ryoo2021tokenlearner}
Michael~S. Ryoo, A.~J. Piergiovanni, Anurag Arnab, Mostafa Dehghani, and Anelia
  Angelova.
\newblock {TokenLearner: Adaptive Space-Time Tokenization for Videos}.
\newblock In \emph{Advances in Neural Information Processing Systems}, pages
  12786--12797, 2021.

\bibitem[Tan et~al.(2026)Tan, Sun, Qin, Adai, Fu, Zhou, Zhang, Xu, Zhu, Shen,
  and Xue]{tan2026lingbotdepth}
Bin Tan, Changjiang Sun, Xiage Qin, Hanat Adai, Zelin Fu, Tianxiang Zhou, Han
  Zhang, Yinghao Xu, Xing Zhu, Yujun Shen, and Nan Xue.
\newblock Masked depth modeling for spatial perception.
\newblock In \emph{European Conference on Computer Vision}, pages 453--470.
  Springer, 2026.

\bibitem[Wang et~al.(2026{\natexlab{a}})Wang, Jin, Lu, Li, Chen, Liu, and
  Wang]{wang2026earlytom}
Hesong Wang, Xin Jin, Lu Lu, Chenhaowen Li, Jian Chen, Qiang Liu, and Huan
  Wang.
\newblock {EarlyTom}: Early token compression completes fast video
  understanding.
\newblock In \emph{Proceedings of the IEEE/CVF Conference on Computer Vision
  and Pattern Recognition}, pages 40559--40568, 2026{\natexlab{a}}.

\bibitem[Wang et~al.(2025{\natexlab{a}})Wang, Chen, Karaev, Vedaldi, Rupprecht,
  and Novotny]{wang2025vggt}
Jianyuan Wang, Minghao Chen, Nikita Karaev, Andrea Vedaldi, Christian
  Rupprecht, and David Novotny.
\newblock {VGGT}: Visual geometry grounded transformer.
\newblock In \emph{Proceedings of the IEEE/CVF Conference on Computer Vision
  and Pattern Recognition}, pages 5294--5306, 2025{\natexlab{a}}.

\bibitem[Wang et~al.(2024{\natexlab{a}})Wang, Leroy, Cabon, Chidlovskii, and
  Revaud]{wang2024dust3r}
Shuzhe Wang, Vincent Leroy, Yohann Cabon, Boris Chidlovskii, and Jerome Revaud.
\newblock {DUSt3R}: Geometric {3D} vision made easy.
\newblock In \emph{Proceedings of the IEEE/CVF Conference on Computer Vision
  and Pattern Recognition}, pages 20697--20709, 2024{\natexlab{a}}.

\bibitem[Wang et~al.(2024{\natexlab{b}})Wang, Mao, Zhu, Xu, Lyu, Li, Chen,
  Zhang, Chen, Xue, Liu, Lu, Lin, and Pang]{wang2024embodiedscan}
Tai Wang, Xiaohan Mao, Chenming Zhu, Runsen Xu, Ruiyuan Lyu, Peisen Li, Xiao
  Chen, Wenwei Zhang, Kai Chen, Tianfan Xue, Xihui Liu, Cewu Lu, Dahua Lin, and
  Jiangmiao Pang.
\newblock {EmbodiedScan}: A holistic multi-modal {3D} perception suite towards
  embodied {AI}.
\newblock In \emph{Proceedings of the IEEE/CVF Conference on Computer Vision
  and Pattern Recognition}, pages 19757--19767, 2024{\natexlab{b}}.

\bibitem[Wang et~al.(2026{\natexlab{b}})Wang, Liu, Gui, Lin, Yang, Liao, Chen,
  and Zhang]{wang2026stc}
Yiyu Wang, Xuyang Liu, Xiyan Gui, Xinying Lin, Boxue Yang, Chenfei Liao, Tailai
  Chen, and Linfeng Zhang.
\newblock Accelerating streaming video large language models via hierarchical
  token compression.
\newblock In \emph{Proceedings of the IEEE/CVF Conference on Computer Vision
  and Pattern Recognition}, pages 18523--18533, 2026{\natexlab{b}}.

\bibitem[Wang et~al.(2025{\natexlab{b}})Wang, Zhou, He, Huang, Yang, Zhang,
  Cheng, Ji, Jin, Zhao, and Zhao]{wang2025spatialclip}
Zehan Wang, Sashuai Zhou, Shaoxuan He, Haifeng Huang, Lihe Yang, Ziang Zhang,
  Xize Cheng, Shengpeng Ji, Tao Jin, Hengshuang Zhao, and Zhou Zhao.
\newblock {SpatialCLIP}: Learning {3D}-aware image representations from
  spatially discriminative language.
\newblock In \emph{Proceedings of the IEEE/CVF Conference on Computer Vision
  and Pattern Recognition}, pages 29656--29666, 2025{\natexlab{b}}.

\bibitem[Yang et~al.(2025{\natexlab{a}})Yang, Yang, Gupta, Han, Fei-Fei, and
  Xie]{yang2025vsibench}
Jihan Yang, Shusheng Yang, Anjali~W. Gupta, Rilyn Han, Li Fei-Fei, and Saining
  Xie.
\newblock Thinking in space: How multimodal large language models see,
  remember, and recall spaces.
\newblock In \emph{Proceedings of the IEEE/CVF Conference on Computer Vision
  and Pattern Recognition}, pages 10632--10643, 2025{\natexlab{a}}.

\bibitem[Yang et~al.(2025{\natexlab{b}})Yang, Chen, Tian, Wang, Li, Yu, and
  Jia]{yang2024visionzip}
Senqiao Yang, Yukang Chen, Zhuotao Tian, Chengyao Wang, Jingyao Li, Bei Yu, and
  Jiaya Jia.
\newblock {VisionZip}: Longer is better but not necessary in vision language
  models.
\newblock In \emph{Proceedings of the IEEE/CVF Conference on Computer Vision
  and Pattern Recognition}, pages 19792--19802, 2025{\natexlab{b}}.

\bibitem[Zhang et~al.(2025{\natexlab{a}})Zhang, Cheng, Lu, Zhang, Zhuo, Cao,
  Guo, She, and Zhang]{zhang2024vispruner}
Qizhe Zhang, Aosong Cheng, Ming Lu, Renrui Zhang, Zhiyong Zhuo, Jiajun Cao,
  Shaobo Guo, Qi She, and Shanghang Zhang.
\newblock Beyond text-visual attention: Exploiting visual cues for effective
  token pruning in {VLMs}.
\newblock In \emph{Proceedings of the IEEE/CVF International Conference on
  Computer Vision}, pages 20857--20867, 2025{\natexlab{a}}.

\bibitem[Zhang et~al.(2025{\natexlab{b}})Zhang, Fang, Yang, and
  Feng]{zhang2025llavamini}
Shaolei Zhang, Qingkai Fang, Zhe Yang, and Yang Feng.
\newblock {LLaVA-Mini}: Efficient image and video large multimodal models with
  one vision token.
\newblock In \emph{International Conference on Learning Representations}, pages
  53285--53310, 2025{\natexlab{b}}.

\bibitem[Zheng et~al.(2025)Zheng, Huang, and Wang]{zheng2024video3d}
Duo Zheng, Shijia Huang, and Liwei Wang.
\newblock Video-{3D} {LLM}: Learning position-aware video representation for
  {3D} scene understanding.
\newblock In \emph{Proceedings of the IEEE/CVF Conference on Computer Vision
  and Pattern Recognition}, pages 8995--9006, 2025.

\bibitem[Zheng et~al.(2026)Zheng, Wu, Li, Fu, Yin, Wang, Hu, Chen, Ma, Zhang,
  and Shen]{zheng2026geogr}
Yongxin Zheng, Hao Wu, Fang Li, Hu Fu, Peiran Yin, Xudong Wang, Haozhe Hu,
  Xinghao Chen, Yunpu Ma, Wei Zhang, and Xiaoyu Shen.
\newblock {GeoGR: Spatial-Semantic Token Compression and Group Routing for
  Efficient 3D VLMs}.
\newblock \emph{arXiv preprint arXiv:2610.13035}, 2026.

\bibitem[Zhu et~al.(2025)Zhu, Wang, Zhang, Pang, and Liu]{zhu2025llava3d}
Chenming Zhu, Tai Wang, Wenwei Zhang, Jiangmiao Pang, and Xihui Liu.
\newblock {LLaVA-3D}: A simple yet effective pathway to empowering {LMMs} with
  {3D} capabilities.
\newblock In \emph{Proceedings of the IEEE/CVF International Conference on
  Computer Vision}, pages 4295--4305, 2025.

\end{thebibliography}
}
\end{document}